\documentclass[10pt]{article}

\usepackage[numbers]{natbib}
\usepackage[top=0.5in, left=1in, right=1in, bottom=0.5in]{geometry}
\usepackage[T1]{fontenc}
\usepackage[scaled=.95]{helvet}  

\usepackage{url}            
\usepackage{booktabs}       
\usepackage{longtable}      
\usepackage{multirow}       
\usepackage{graphicx}       
\usepackage{amsfonts}       
\usepackage{amsmath}        
\usepackage{amssymb}        
\usepackage{amsthm}         
\usepackage{algorithm}      
\usepackage{algorithmic}    
\usepackage{float}          
\usepackage{wrapfig}        
\usepackage{nicefrac}       
\usepackage{microtype}      
\usepackage{xcolor}         
\usepackage{enumitem}       
\usepackage{subcaption}     
\usepackage{makecell}       
\usepackage{placeins}       
\usepackage{hyperref}

\definecolor{linkblue}{HTML}{1766B5}
\hypersetup{colorlinks=true, linkcolor=linkblue, citecolor=linkblue, urlcolor=linkblue, filecolor=linkblue,
  pdftitle={A Memory You Can't Recall Is No Memory at All: MEMENTO for Query-Agnostic KV Cache Compression in Multi-Turn Inference},
  pdfauthor={Liangzhao Chen, Hoang Anh Duy Le, Jianwen Xie, Zhuang Wang, Anshumali Shrivastava, Zhaozhuo Xu}}

\usepackage[normalem]{ulem}
\definecolor{clznote}{HTML}{B5451B}
\newif\ifclznotes \clznotestrue

\usepackage{amsmath,amsfonts,bm}

\def\eqref#1{equation~\ref{#1}}

\def\1{\bm{1}}

\DeclareMathAlphabet{\mathsfit}{\encodingdefault}{\sfdefault}{m}{sl}
\SetMathAlphabet{\mathsfit}{bold}{\encodingdefault}{\sfdefault}{bx}{n}

\newtheorem{theorem}{Theorem}
\newtheorem{lemma}{Lemma}
\newtheorem{proposition}{Proposition}
\newtheorem{corollary}{Corollary}
\theoremstyle{definition}

\newtheorem{definition}{Definition}

\begin{document}

\begingroup
\setlength{\parindent}{0pt}

{\raggedright\sffamily\bfseries\fontsize{20}{25}\selectfont
    A Memory You Can't Recall Is No Memory at All: MEMENTO for Query-Agnostic KV Cache Compression in Multi-Turn Inference\par}

\vspace{0.9em}
{\raggedright\sffamily\bfseries\fontsize{12}{16}\selectfont
    \textcolor{linkblue}{Liangzhao Chen}\textsuperscript{\dag,1}, \textcolor{linkblue}{Hoang Anh Duy Le}\textsuperscript{\dag,2}, \textcolor{linkblue}{Jianwen Xie}\textsuperscript{3}, \textcolor{linkblue}{Zhuang Wang}\textsuperscript{2}, \textcolor{linkblue}{Anshumali Shrivastava}\textsuperscript{2}, \textcolor{linkblue}{Zhaozhuo Xu}\textsuperscript{\ddag,4}\par}

\vspace{0.5em}
{\raggedright
    \textsuperscript{1}University of Michigan - Ann Arbor \textperiodcentered\ \textsuperscript{2}Rice University \textperiodcentered\ \textsuperscript{3}Lambda
    \textperiodcentered\ \textsuperscript{4}Workato\par}

\par\vspace{2pt}
{\small\color{gray}\textsuperscript{\dag}\,Joint first author\qquad\textsuperscript{\ddag}\,Corresponding author}

\vspace{1.3em}
{\sffamily\bfseries\large Abstract\par}
\vspace{0.25em}
In multi-turn agentic inference the information a turn needs can lie anywhere in
a context that grows without bound across user requests and tool interactions,
yet a limited budget forces the KV cache (the model's memory) to keep only the
entries that look most important now, evicting the rest before it is known if a
later turn will need them. We argue that such a memory is useful only when it is
both available and accessible to attention: the entries worth retaining are not
those that look important now but those future queries will attend to. Yet
existing eviction policies score tokens by static heuristics or current-query
attention, so a token that spikes once can outlive one that later queries attend
to repeatedly, only to remain inaccessible itself. We
propose \textbf{MEMENTO}, a training-free KV cache eviction method that measures
accessibility directly by letting the model reread its memory context. Since
decoding is memory-bound, MEMENTO batches rereading into the decoding forward
pass at a cost of only $1+\epsilon$ forward passes per step. Our geometric
analysis shows that the tokens MEMENTO retains are accessible to more future
queries than those selected by current-query attention, so that at the same
budget it incurs a lower expected attention-output error. Across
BrowseComp-Plus, $\tau^2$-bench, and SWE-bench Verified with two 30B-scale
reasoning models, MEMENTO outperforms eviction baselines and, with Muse-Glimmer-30B,
nearly matches full-cache accuracy on BrowseComp-Plus and SWE-bench Verified
with as little as 12\% of the full-attention KV cache.\par

\vspace{0.8em}
\par 

\vspace{0.7em}
\rule{\textwidth}{0.4pt}\par
\vspace{0.35em}
{\sffamily\bfseries Date:} \today\par
\vspace{0.15em}
{\sffamily\bfseries Correspondence:} Zhaozhuo Xu \textperiodcentered\ \href{mailto:zhaozhuo.xu@workato.com}{zhaozhuo.xu@workato.com} \par
\endgroup

\vspace{1.2em}

\section{Introduction}
\label{sec:intro}

Cognitive psychology draws a line that everyday intuition misses: a memory
being \emph{stored} is not the same as a memory being \emph{accessible}.
In their classic study of word recall, \citet{tulving1966availability}
separate the \emph{availability} of a trace, its continued presence in
memory because it once seemed important, from its \emph{accessibility}, whether a
cue can bring it back:
subjects failed to recall words they demonstrably still held, then
recovered them the moment the right category cue was supplied. What governs behavior at a given moment is thus not what is stored but
what can be recalled, and \textbf{a memory the model cannot recall is, for
    the purposes of the present response, no memory at all.}

A transformer's key--value (KV) cache is exactly such a store, and attention is
how the model recalls from it: a \emph{cue} enters attention as \emph{queries},
whose softmax selects among cached KV entries, which are recalled and which stay dormant, much as cognitive models of human
recall sample among traces~\citep{raaijmakers1981sam}. Tulving's distinction
transfers verbatim: a token is \emph{available} as long as it remains
in the cache, but \emph{accessible} only when future queries consistently attend
to it, so a token that draws a single burst of attention and then lies dormant is
available yet inaccessible. \textbf{Accessibility is thus a relation, not a property a token carries on
    its own}: it depends on which queries arrive and, through the softmax, on every
other KV entry competing for their attention, so it can be read off neither the
token itself nor the queries seen so far.

This is harmless as long as the cache can hold every token. Multi-turn agentic
workloads, however, grow the KV cache without limit as
reasoning, tool calls, and observations accumulate
\citep{anthropic_claudecode,openai_codex,google_antigravity,moonshot_kimik3}, and
a limited KV cache budget forces the inference stack to evict tokens
\emph{before} it knows which later turn will need them. Eviction must then judge
accessibility from precisely what cannot reveal it: among the important tokens,
those worth retaining are the ones future queries will consistently attend to,
yet a policy can consult only the token itself and the queries seen so far.
Query-agnostic policies consult the first, scoring each token by heuristics
computed from the cache, such as its position, key geometry, or attention
statistics \citep{xiao2024efficient,park2025keydiff,devoto2025expected}: this
avoids overfitting to a single request but measures what the cache holds rather
than where future attention will go. Query-dependent policies consult the second,
scoring each token by the attention of the \emph{current} request
\citep{li2024snapkv,oren2024transformers,tang2024quest,behnam2025rocketkv,le2026sketchwalk}:
this specializes the surviving cache to the cue already seen. Neither answers the
question that accessibility poses:
\begin{center}
    \textit{Which cached tokens will future queries consistently attend to?}
\end{center}
A token that spikes once can therefore outlive one that future queries
consistently attend to, and because eviction is irreversible, the budget spent on the first
is wasted while the loss of the second is inherited by every later turn.

\textbf{Accessibility can only be measured by recall itself.} The faithful test
is to issue the cue a future turn will bring and observe which tokens its queries
attend to, yet at eviction time that cue does not exist. Writers face the same
difficulty at every sentence and meet it by rereading: what they have just
written becomes their own cue, keeping available the memories the next sentence
might draw on~\citep{hayes1980identifying,kellogg1996model}. We let the model do
the same. MEMENTO splits the growing context into short \emph{chunks} and, once a
chunk is complete, feeds it to the model a second time, so that the model rereads
its own memory context and the text it has just processed becomes its cue. By
analogy with the writer, the tokens this reread attends to are those the next
turns are likely to draw on, which makes the reread a stand-in for the future cue.

\begin{figure}[t]
    \centering
    \includegraphics[width=\linewidth]{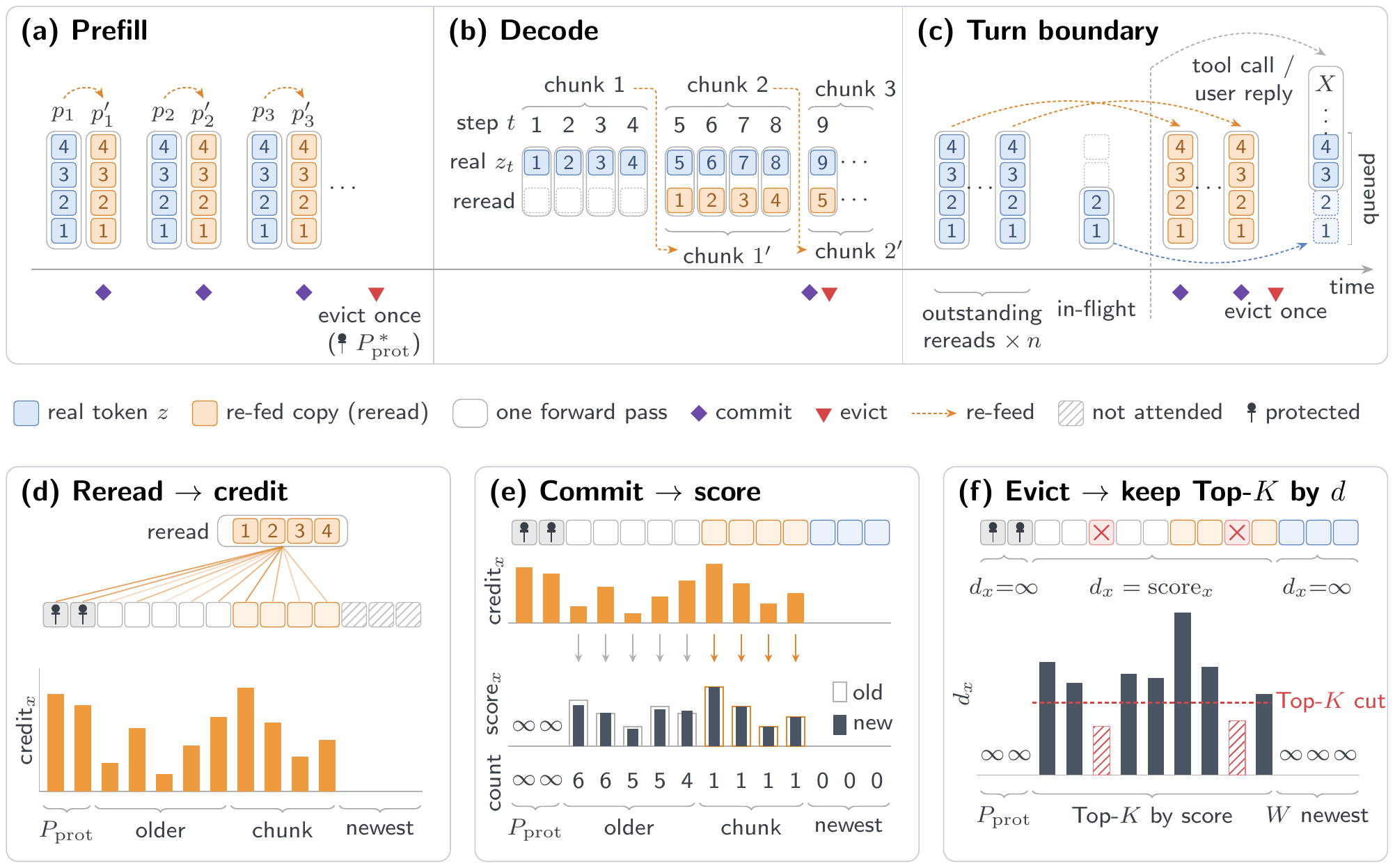}
    \caption{\textbf{Overview of MEMENTO.}
        \emph{Top:} one agentic turn.
        \textbf{(a)}~Each prompt chunk $p_k$ is reread as $p'_k$, which sees $p_1,\dots,p_k$.
        \textbf{(b)}~During decoding, one re-fed token shares each real forward; every $B$ re-feeds commit and evict.
        \textbf{(c)}~At a turn boundary, outstanding rereads are drained, eviction runs, and the returned input $X$ is prefilled and queued.
        \emph{Bottom:} one head of the cache. \textbf{(d)}~Credit accrues as a maximum over re-fed tokens; \textbf{(e)}~a commit folds it into a running mean; \textbf{(f)}~eviction keeps the top-$K$ entries, exempting $P_{\mathrm{prot}}$ and the $W$ newest.}
    \label{fig:method}
\end{figure}

Rereading every chunk is useful only if it is cheap: run as separate forward
passes, it would double the decoding latency of every turn. An agentic session,
however, is decoded as a stream \citep{duong2026nexus}, and every decoding step is
memory-bound: it reads all the weights and the KV cache to emit a single token,
leaving compute idle \citep{pope2023efficiently}. We therefore \emph{batch} rereading on the fly into
the decoding stream itself: while the next chunk is decoded, the completed chunk
is reread, alongside the token being decoded. The re-fed token reuses the weight and cache reads the step
already performs, so scoring costs only $1+\epsilon$ forward passes per step.

We introduce \textbf{MEMENTO}, a training-free KV cache eviction method that
retains what the model can recall through \emph{interleaved rereading}: rereading
scores each cached token by its accessibility, and interleaving it with decoding
makes that scoring nearly free. The resulting policy consults no request, keeps pace
with a cache that never stops growing, and retains the tokens future queries
consistently attend to rather than those that merely spiked under the current
request yet remained inaccessible in the future. Our
geometric analysis (Section~\ref{sec:theory}) shows that, under explicit coverage
and value-separation conditions, these tokens are accessible to more future
queries than those selected by current-query attention, so that at the same
budget MEMENTO incurs a lower expected attention-output error.

Our contributions are fourfold:
\begin{itemize}[nosep, leftmargin=*]
    \item \textbf{Accessibility as the retention criterion.} Under a limited KV cache
          budget, what to preserve among important tokens is not how important a token
          appears at eviction time but whether future queries will consistently attend to it.
    \item \textbf{Rereading as a measure of accessibility.} Rereading its memory
          context turns the model's own attention into a test of which cached tokens
          later turns are likely to attend to (Section~\ref{sec:method}).
    \item \textbf{Interleaved decoding.} Rereading shares the forward passes that
          decode the next chunk, so scoring costs $1+\epsilon$ forward passes per step
          rather than $2$ (Section~\ref{sec:exp-speed}).
    \item \textbf{Better performance on multi-turn agentic workloads.} On BrowseComp-Plus,
          $\tau^2$-bench and SWE-bench Verified with Muse-Glimmer-30B and Qwen3.8-27B,
          MEMENTO attains the highest accuracy among the eviction methods we evaluate at
          the same budget, and narrows the gap to the full KV cache (Section~\ref{sec:exp-main}).
\end{itemize}

\section{MEMENTO: Streaming Memory with Interleaved Rereading}
\label{sec:method}

We introduce MEMENTO, a query-agnostic KV cache compression method for multi-turn
inference. A \emph{turn} consists of an incoming user or tool input followed by a
decoding episode, and a \emph{session} is a sequence of turns that share one cache budget. Text
enters the KV cache $\mathcal{C}$ of the model $f$ in blocks of $B$ tokens, called
\emph{chunks}, whether it is generated by the model or returned by a tool. Under a fixed
memory budget, MEMENTO must select which cached entries to retain without access to the
turns that will later attend to them. Only a \emph{protected prefix}
$P_{\mathrm{prot}}$ is exempt and never evicted. Algorithm~\ref{alg:memento-decode} gives the
loop MEMENTO runs at every decoding step.

\noindent\textbf{Score as a reader, not a writer.}
An entry is worth keeping if future queries will consistently attend to it, yet those
queries do not exist yet. Like a human writer who rereads what was just written
(Section~\ref{sec:intro}), MEMENTO gives its tokens two roles. During decoding, a token
is a \emph{writer}: its query exists to produce the next token, so its attention goes to
whatever that prediction needs. Re-feeding a completed chunk turns the same tokens into
\emph{readers}. Their continuation already sits in the context, so their queries have
nothing left to produce and act purely as a cue, as a human writer's own text does
when reread. \textbf{The reader thus stands in for the future cue: the KV entries it
  attends to are those the next turns are more likely to draw on.}

\noindent\textbf{The reread.}
Follow one chunk through a turn. As the model decodes, its tokens are written to
$\mathcal{C}$ and collected in a buffer; once $B$ of them have accumulated, the chunk is
complete and joins a first-in, first-out queue of chunks waiting to be reread. When
it reaches the head of the queue, MEMENTO feeds the chunk to the model a second time, placing the copies
immediately after the originals, and records how strongly each cached entry is attended
to by the re-fed queries.
\begin{definition}[Reread]
  \label{def:probe}
  Let $c=(c_1,\dots,c_B)$ be a completed chunk whose last token sits at position
  $\mathrm{end}(c)$, and let $\mathcal{C}_{\le \mathrm{end}(c)}$ be the cached entries at
  positions up to $\mathrm{end}(c)$. The \emph{reread} of $c$ feeds $c_1,\dots,c_B$
  to $f$ again at positions $\mathrm{end}(c)+1,\dots,\mathrm{end}(c)+B$. We write
  $\mathrm{Reread.KV}_{\le r}$ for the KV of the first $r$ re-fed copies. In each
  full-attention layer and KV head, the query $q_r$ of the $r$-th copy gives every
  $x\in\mathcal{C}_{\le \mathrm{end}(c)}$ the weight
  \begin{equation*}
    a_{r,x}=\frac{\exp(q_r^\top k_x/\sqrt d)}
    {\sum_{j\in\mathcal{C}_{\le \mathrm{end}(c)}\cup\mathrm{Reread.KV}_{\le r}}
      \exp(q_r^\top k_j/\sqrt d)},
    \qquad
    \mathrm{credit}_x=\max_{1\le r\le B}a_{r,x},
  \end{equation*}
  and $\mathrm{credit}_x$ is the reread's \emph{credit} for $x$. Under grouped-query
  attention the maximum also runs over the query heads that share a KV head. The re-fed
  KV never enters $\mathcal{C}$, and the logits of the re-fed tokens are discarded.
\end{definition}

\begin{algorithm}[t]
  \caption{MEMENTO \textsc{Decode}: one iteration per decoding step.}
  \label{alg:memento-decode}
  \footnotesize
  \begin{algorithmic}[1]
    \REQUIRE chunk size $B$; budget $K$; window $W$
    \REQUIRE state $\mathcal{C}$, score, count, Pending, Buffer, Reread
    \FOR{each decoding token $z$ of the turn}
    \STATE \textbf{if} $\mathrm{Reread}=\textsc{none}$ \textbf{and} $\mathrm{Pending}\neq\emptyset$ \textbf{then}
    \STATE \quad \textsc{StartReread}$(\mathrm{Pending}.\mathrm{pop}())$ \label{ln:start}
    \STATE $\mathrm{batch}\leftarrow\big[(z,\,\mathcal{C})\big]$ \label{ln:batch}
    \STATE \textbf{if} $\mathrm{Reread}\neq\textsc{none}$ \textbf{then}
    \STATE \quad $\mathrm{batch}.\mathrm{append}\big(\mathrm{Reread}.\textsc{nextToken}()\big)$
    \STATE $\big[\ell^{\mathrm{real}},\,a\big]\leftarrow f(\mathrm{batch})$;\; $z'\sim\ell^{\mathrm{real}}$ \label{ln:forward}
    \STATE append the KV of $z$ to $\mathcal{C}$
    \IF{$\mathrm{Reread}\neq\textsc{none}$}
    \STATE $\mathrm{Reread.credit}_x\leftarrow\max(\mathrm{Reread.credit}_x,\,a_x)$
    \STATE \quad for all $x\in\mathcal{C}_{\le\mathrm{Reread.end}}$
    \STATE append the re-fed token's KV to $\mathrm{Reread.KV}$ \label{ln:refed}
    \STATE $\mathrm{Reread.pos}\leftarrow\mathrm{Reread.pos}+1$
    \STATE \textbf{if} $\mathrm{Reread.pos}>B$ \textbf{then} \textsc{CommitRecall}$()$; \textsc{Evict}$()$ \label{ln:commit}
    \ENDIF
    \STATE $\mathrm{count}_z\leftarrow0$;\; $\mathrm{Buffer}.\mathrm{append}(z)$ \label{ln:count}
    \STATE \textbf{if} $|\mathrm{Buffer}|=B$ \textbf{then} $\mathrm{Pending}.\mathrm{push}(\mathrm{Buffer})$;
    \STATE \quad $\mathrm{Buffer}\leftarrow[\,]$ \label{ln:buffer}
    \ENDFOR
    \STATE \textbf{procedure} \textsc{StartReread}$(\mathrm{chunk})$
    \STATE \quad $\mathrm{Reread}\leftarrow\{\mathrm{chunk},\ \mathrm{pos}=1,\ \mathrm{end}=\mathrm{end}(\mathrm{chunk}),$
    \STATE \quad\quad $\mathrm{KV}=\emptyset,\ \mathrm{credit}\equiv0\}$
    \STATE \textbf{procedure} $\mathrm{Reread}.\textsc{nextToken}()$
    \STATE \quad \textbf{return} $\big(\mathrm{Reread.chunk}[\mathrm{Reread.pos}],$
      \STATE \quad\quad $\mathcal{C}_{\le\mathrm{Reread.end}}\cup\mathrm{Reread.KV}\big)$
    \item[]
    \STATE \textbf{procedure} \textsc{CommitRecall}$()$
    \STATE \quad for $i\in\mathrm{Reread.chunk}$: $\mathrm{score}_i\leftarrow\mathrm{Reread.credit}_i$, $\mathrm{count}_i\leftarrow1$
    \STATE \quad for finite-scored older $j$:
    \STATE \quad\quad $\mathrm{score}_j\leftarrow\frac{\mathrm{count}_j\cdot\mathrm{score}_j+\mathrm{Reread.credit}_j}{\mathrm{count}_j+1}$
    \STATE \quad\quad $\mathrm{count}_j\leftarrow\mathrm{count}_j+1$
    \STATE \quad $\mathrm{Reread}\leftarrow\textsc{none}$
    \STATE \textbf{procedure} \textsc{Evict}$()$ \quad \texttt{\# Definition~\ref{def:evict}}
    \STATE \quad \textbf{if} $|\mathcal{C}|>K$ \textbf{then} $\mathcal{C}\leftarrow\textsc{TopK}\big(\mathcal{C},\,K;\ \text{key}=d\big)$
  \end{algorithmic}
\end{algorithm}

\noindent\textbf{Many rereads, one score.}
MEMENTO rereads every chunk, so a cached entry is credited by many rereads, and its
score is their mean.
\begin{definition}[Recall score]
  \label{def:score}
  For a cached entry $x$, let $\mathcal{T}_x$ be the committed rereads that attended to $x$,
  that is, whose cached entries $\mathcal{C}_{\le \mathrm{end}(c)}$ contained $x$: the reread of
  its own chunk and every later reread while $x$ stays cached. With $\mathrm{count}_x=|\mathcal{T}_x|$ and
  $\mathrm{credit}^{(t)}_x$ the credit of reread $t$, the \emph{recall score} of $x$ is
  \begin{equation}
    \mathrm{score}_x=
    \begin{cases}
      +\infty                                                                                 & \text{if } x\in P_{\mathrm{prot}} \text{ or } \mathrm{count}_x=0, \\[2pt]
      \dfrac{1}{\mathrm{count}_x}\displaystyle\sum_{t\in\mathcal{T}_x}\mathrm{credit}^{(t)}_x & \text{otherwise}.
    \end{cases}
    \label{eq:stream-score}
  \end{equation}
\end{definition}
A newly generated entry starts with $\mathrm{count}=0$ and so is exempt from eviction
until its first reread commits. Each committed reread then folds its credit into the
running mean of every entry it attended to.

\noindent\textbf{Letting go.}
Scores change only when a reread commits, so this is when MEMENTO decides what to
evict. After
folding in the new credits, it checks the budget and, if the cache exceeds it, evicts
the lowest-scored entries. The $W$ newest entries are exempt: no reread has reached them
yet, and the writer is the most likely to attend to them in the next steps.
\begin{definition}[Eviction]
  \label{def:evict}
  Let the \emph{budget} $K$ be the number of entries the cache may hold across all
  full-attention layers and KV heads, reported per KV head as $M$, and let $W$ be the
  recency window. Whenever $|\mathcal{C}|>K$, MEMENTO ranks entries by the decision score
  \[
    d_x=
    \begin{cases}
      +\infty          & \text{if } x \text{ is among the } W \text{ newest entries of its head}, \\
      \mathrm{score}_x & \text{otherwise},
    \end{cases}
  \]
  and keeps the highest-ranked entries the budget allows,
  $\mathcal{C}\gets\textsc{TopK}\big(\mathcal{C},\;K;\;\text{key}=d\big)$.
\end{definition}

\noindent\textbf{Reading while writing.}
Run as separate forwards, the rereads would double the decoding latency of
a turn. A decoding step, however, processes a single token and is bound by memory
bandwidth, leaving room for some more tokens at little cost, much as writers reread on
capacity that typing leaves idle~\citep{kellogg1996model,olive2014toward,alamargot2007parallel}.
MEMENTO therefore batches rereading with writing: at every step the real token $z$
and the next re-fed copy $c_r$ share a \textbf{single batched forward}
(Algorithm~\ref{alg:memento-decode}, lines~\ref{ln:batch}--\ref{ln:forward}), each with its own position
and mask. Only $z$ attends to all of $\mathcal{C}$, emits logits and enters the cache, while
$c_r$ attends to $\mathcal{C}_{\le\mathrm{end}(c)}$ and the copies before it, and only
updates the credits. A chunk is thus reread over the
$B$ steps in which the next chunk is written. Because the reader reuses the weight and
cache reads the writer already performs, \textbf{scoring costs $1+\epsilon$ forwards per
  step rather than $2$}.

\noindent\textbf{Reading without a writer.}
At the start of a session no decoding token is available to batch the reader with. The
first prompt $P$ is split into chunks of $B_0$ tokens and reread chunk by chunk with
forwards of its own, the copy of each chunk attending only to that chunk and the ones
before it, at a one-time cost of $|P|$ auxiliary tokens
(Algorithm~\ref{alg:memento-prefill}, Appendix~\ref{app:algorithms}).

\section{Why Rereading Works}
\label{sec:why}

\subsection{Empirical Evidence: Rereading Predicts Future Recall}
\label{sec:evidence}

\noindent\textbf{Setup.}
We record full-cache agent sessions of Muse-Glimmer-30B on
BrowseComp-Plus and $\tau^2$-bench retail. A \emph{turn} reads one input (a
user message or tool result) and writes a reply. After each turn, every
method keeps $M=4096$ KV per head out of the evictable cache $I_t$,
using only what has been generated so far. We then check how well the kept
KV serve the next turn, which the full cache lets us observe.
As references we add two oracles that see the future. The \emph{request oracle}
scores KV by the attention of the next turn's input (the user message or tool
result), which no eviction method, query-agnostic or query-dependent, can see at
eviction time (marked $^\dagger$). The \emph{Oracle} scores KV by the attention of the
whole next turn, including the reply it writes, an upper bound.

\begin{table}[t]
  \centering
  \footnotesize
  \captionsetup[subtable]{font=footnotesize,skip=2pt}
  \caption{\textbf{What each eviction rule keeps.} Muse-Glimmer-30B, $M=4096$; (a) and (b) on BrowseComp-Plus, (c) on BrowseComp-Plus and $\tau^2$-bench retail. Higher is better. $^\dagger$Sees the next request.}
  \label{tab:ev-cue}
  \setlength{\tabcolsep}{3pt}
  \begin{minipage}[t]{0.31\linewidth}
    \begin{subtable}{\linewidth}
      \centering
      \caption{Overlap (\%) of the kept KV with the KV kept by Oracle (the $M$ KV the next turn attends to most).}
      \label{tab:ev-relational}
      \begin{tabular}{@{}lc@{}}
        \toprule
        Eviction rule                 & Overlap       \\
        \midrule
        Random                        & 29.0          \\
        \midrule
        Key norm                      & 29.4          \\
        Value norm                    & 30.8          \\
        Key distinctiveness (KeyDiff) & 21.5          \\
        Past attention (H2O)          & 51.2          \\
        SnapKV                        & 54.1          \\
        \midrule
        MEMENTO                       & \textbf{56.1} \\
        \midrule
        Request oracle$^\dagger$      & 88.5          \\
        Oracle                        & 100           \\
        \bottomrule
      \end{tabular}
    \end{subtable}
  \end{minipage}\hfill
  \begin{minipage}[t]{0.66\linewidth}
    \begin{subtable}{\linewidth}
      \centering
      \caption{Kept rate (\%): share of the most-attended KV $k$ turns after an eviction that are still kept.}
      \label{tab:ev-holes}
      \begin{tabular}{@{}lcccc@{}}
        \toprule
                                 & $k{=}1$       & $2$           & $4$           & $8$           \\
        \midrule
        Past attention (H2O)     & 77.4          & 77.3          & 77.4          & 75.0          \\
        SnapKV                   & 88.9          & 86.4          & 82.5          & 67.9          \\
        Request oracle$^\dagger$ & 84.7          & 82.5          & 79.1          & 69.3          \\
        MEMENTO                  & \textbf{89.2} & \textbf{87.2} & \textbf{84.3} & \textbf{78.0} \\
        \bottomrule
      \end{tabular}
    \end{subtable}

    \medskip
    \begin{subtable}{\linewidth}
      \centering
      \caption{Attention on kept KV (\%): in the full-cache run, the share of the next turn's attention to $I_t$ that goes to KV the rule keeps; the rest goes to KV it evicts.}
      \label{tab:ev-predict}
      \setlength{\tabcolsep}{3pt}
      \resizebox{\linewidth}{!}{%
        \begin{tabular}{@{}l ccccccccc@{}}
          \toprule
          Eviction rule   & Oracle & Random & \makecell{Streaming                                           \\LLM} & KeyDiff & LagKV & \makecell{Past attn.\\(H2O)} & SnapKV & \makecell{Request\\oracle$^\dagger$} & MEMENTO \\
          \midrule
          BrowseComp-Plus & 82.6   & 29.1   & 33.2                & 19.8 & 28.2 & 61.5 & 63.8 & 79.9 & 65.1 \\
          $\tau^2$-bench  & 96.4   & 58.2   & 67.6                & 46.6 & 65.0 & 83.8 & 86.3 & 94.4 & 88.4 \\
          \bottomrule
        \end{tabular}%
      }
    \end{subtable}
  \end{minipage}
\end{table}
\noindent\textbf{F1: Key and value statistics do not tell which KV the next turn will read; rereading does.}
Keeping KV by key norm, value norm or key distinctiveness
matches the next turn's top KV no better than random (21.5--30.8\% vs
29.0\%, Table~\ref{tab:ev-relational}). Without seeing the request, MEMENTO
reaches 56.1\%, the most of any rule that sees only the past (SnapKV 54.1\%,
past attention 51.2\%).

\noindent\textbf{F2: Even with the request in hand, query-dependent eviction drops KV that later turns need.}
Scoring by the request keeps what it needs, but
evicted KV never come back. Table~\ref{tab:ev-holes} takes the KV
that each decoding query (per token and head) attends to most
$k$ turns after an eviction, and counts how often it is still
kept. Eight turns later, the request oracle keeps 69.6\% of them and
MEMENTO keeps 78.0\%. Even the next request, which no eviction method can see,
keeps fewer of these KV than rereading does at every $k$: accessibility depends on
many future queries and cannot be read from any single one of them.

\noindent\textbf{F3: Of all rules that see only the past, MEMENTO keeps the KV that draw the most of the next turn's attention.}
In the full-cache run, the next turn's queries attend over all of $I_t$.
Table~\ref{tab:ev-predict} splits that attention between the KV a rule keeps,
which the next turn can still read, and the KV it evicts, which the next turn
no longer can. On BrowseComp-Plus, 65.1\% of the attention goes
to KV MEMENTO keeps, about twice or more the share for StreamingLLM, KeyDiff and LagKV
(19.8--33.2\%), and more than the share for SnapKV (63.8\%) and past attention (61.5\%),
which score by the queries already seen. On $\tau^2$-bench MEMENTO again keeps
the most attention of any rule that sees only the past (88.4\% vs 86.3\% for SnapKV).

\subsection{Theoretical Analysis: Reread Witnesses of Retrieval Cells}
\label{sec:theory}

We interpret rereading through the geometry of
maximum-inner-product retrieval, for one layer and one head with fixed
query and KV representations; formal statements and proofs are in
Appendix~\ref{app:theory}. The keys of a cache partition query space
into \emph{retrieval cells}: the cell $\mathcal{C}_i$ of entry $i$ is the
set of queries whose largest logit is on $i$, a power cell with site
$k_i$ and weight $\|k_i\|_2^2$~\citep{aurenhammer1987power}. A reread
query that lands in $\mathcal{C}_i$ and gives $i$ attention at least the
eviction threshold $\tau$ (the lowest score the budget retains)
\emph{witnesses} that cell. The recall
score of Eq.~(\ref{eq:stream-score}) averages non-negative credits, so a
witness of strength $s$ keeps $i$ retained for as long as
$s\ge\mathrm{count}_i\,\tau$: retention is guaranteed at the entry's own
reread, lasts longer the stronger the witness, and is extended whenever a
later reread recalls $i$ again. A future query need not resemble its
witness; it only needs to fall in the cell of an entry retained in
this way with a logit margin
$\gamma$ over every other entry. We call the union of these regions the
covered region $\Omega_{\tau,\gamma}$ of the current cache state.

\noindent\textbf{Results.} For a query in
$\Omega_{\tau,\gamma}$, evicting $m$ entries leaves the winning key
unchanged and moves the attention output by at most
$2V\,me^{-\gamma}/(1+me^{-\gamma})$, where $\|v_i\|_2\le V$; over a
future-query distribution, the expected error adds at most $2V$ times the
uncovered probability $\delta_{\tau,\gamma}$
(Proposition~\ref{prop:geometric-recall}).
Theorem~\ref{thm:query-shift-advantage} compares this bound with a
query-dependent policy that keeps the same number of entries, chosen by
the current request. Suppose that with probability $\pi$ a later query
puts attention at least $1-\varepsilon_D$ on an entry that the policy
discarded, whose value lies at distance at least $\Delta$ from the convex
hull of the retained values. Then the policy's expected error is at least
$\pi(\Delta-2V\varepsilon_D)_+$, and rereading has the lower expected
future-query error whenever its bound falls below this one. The
comparison is conditional: when the current request predicts future
needs well, $\pi$ is small and query-dependent selection can win. Because
eviction is irreversible, reselecting at the next turn cannot recover
what an earlier turn evicted, so the per-turn advantage accumulates over
a session (Appendix~\ref{app:theory-multiturn}).

\section{Experiments}
\label{sec:experiment}

We evaluate MEMENTO on three models and three agentic benchmarks in the streaming regime: every method evicts during prefill and decoding, except a protected prefix, and an evicted entry never returns. The section answers two questions. How close does MEMENTO come to the full KV cache's accuracy when the cache is bounded to a fixed budget, and how does it compare with existing eviction methods (Section~\ref{sec:exp-main})? What does the bounded cache buy in speed and memory (Section~\ref{sec:exp-speed})? Section~\ref{sec:exp-ablation} then ablates the parts of the method. Appendix~\ref{app:experiment} gives the full protocol, the complete result tables, further ablations (Appendix~\ref{app:ablations}) and a comparison with trained gates (Appendix~\ref{app:fastkvzip}).

\subsection{Setup}
\label{sec:exp-setup}

\noindent\textbf{Models.}
We use Muse-Glimmer-30B \citep{museglimmer2026}, Qwen3.8-27B \citep{qwen38} and Qwen3-8B \citep{yang2025qwen3}, with reasoning on. Only the full-attention layers are scored and evicted.

\noindent\textbf{Benchmarks.}
The three benchmarks differ in when the information that decides a task enters the context. On BrowseComp-Plus \citep{chen2025browsecompplus}, web search over a fixed corpus, the question arrives first and the evidence arrives later, in documents retrieved many searches apart. On $\tau^2$-bench \citep{barres2025tau2}, customer service in three domains (retail, telecom, banking), the policy and the tool schemas arrive first, in a prompt that exceeds the budget on nearly every task, and the requests that decide which of the policy's rules apply arrive later. On SWE-bench Verified \citep{jimenez2024swebench}, software engineering with a \texttt{bash} tool, the issue arrives first, and the code and the test output arrive later. Table~\ref{tab:protocol} in the appendix gives the harnesses, session statistics and limits.

\noindent\textbf{Metrics.}
Each benchmark keeps its own metric, and higher is better for all three: accuracy on BrowseComp-Plus, judged by Qwen3-32B; pass$^1$ on $\tau^2$-bench, one trial per task; and the resolved rate on SWE-bench Verified, from the official harness. The appendix also reports cache size as KV/head, the mean number of entries per KV head on the evicted layers, which checks that every method stays at its budget.

\noindent\textbf{Baselines.}
The reference is the full KV cache. Seven eviction methods run against MEMENTO. Four are query-agnostic and rank an entry by what it contains or where it sits: StreamingLLM \citep{xiao2024efficient} by position, KeyDiff \citep{park2025keydiff} by key geometry, Expected Attention \citep{devoto2025expected} by attention statistics and LagKV \citep{liang2025lagkv} by lag-relative key and value statistics. Three rank an entry by the attention of queries already seen: H2O \citep{zhang2023h2o} by the attention accumulated over every query so far, prompt and tool output included, and the query-dependent SnapKV \citep{li2024snapkv} and RocketKV \citep{behnam2025rocketkv} by the attention of the newest tokens at each eviction (Appendix~\ref{app:qdep}). Every method runs end to end in the same streaming regime, at the same budget and with the same protected prefix. They differ in one respect that we control for: the four query-agnostic baselines keep exactly $M$ entries per KV head, as their releases do, while MEMENTO, H2O, SnapKV and RocketKV spend $M$ per head on average under one global threshold across layers and heads; Section~\ref{sec:exp-allocation} runs both allocations and finds that the allocation is not what separates the methods. Two trained baselines, FastKVzip and DBTrimKV, are compared separately in Appendix~\ref{app:fastkvzip}.

\noindent\textbf{MEMENTO and implementation.}
Unless stated, $M=4096$ entries per KV head ($8192$ on SWE-bench Verified), block size $B=128$, recency window $W=256$ and prefill chunk $B_0=2048$. The accuracy runs use HuggingFace Transformers, and the throughput and memory runs use our vLLM implementation on one H200 GPU (Appendix~\ref{app:speed}). Each method is run once per benchmark and model, with seed 42.

\subsection{Accuracy Under a Fixed Budget}
\label{sec:exp-main}

\begin{table}[t]
  \centering
  \footnotesize
  \setlength{\tabcolsep}{4.5pt}
  \renewcommand{\arraystretch}{0.87}
  \caption{\textbf{Accuracy under a fixed budget.} BrowseComp-Plus accuracy and $\tau^2$-bench pass$^1$ (\%) at $M=4096$ entries per KV head; Muse is Muse-Glimmer-30B and Qwen is Qwen3.8-27B. Bold: best eviction method per column. Tables~\ref{tab:bcp-full} and~\ref{tab:tau-full} add Qwen3-8B and cache sizes, and Table~\ref{tab:bcp-full} counts and confidence intervals.}
  \label{tab:bcp}
  \label{tab:tau}
  \begin{tabular}{@{}l cc ccc ccc@{}}
    \toprule
                       & \multicolumn{2}{c}{BrowseComp-Plus} & \multicolumn{3}{c}{$\tau^2$-bench, Muse} & \multicolumn{3}{c@{}}{$\tau^2$-bench, Qwen}                                                                                 \\
    \cmidrule(lr){2-3} \cmidrule(lr){4-6} \cmidrule(l){7-9}
    Method             & Muse                                & Qwen                                     & retail                                      & telecom       & banking       & retail        & telecom       & banking       \\
    \midrule
    Full KV cache      & 55.0                                & 58.0                                     & 83.3                                        & 92.1          & 43.3          & 86.0          & 93.0          & 42.3          \\
    \midrule
    \multicolumn{9}{@{}l}{\textit{Query-agnostic eviction}}                                                                                                                                                                           \\
    StreamingLLM       & 5.0                                 & 19.5                                     & 36.8                                        & 23.7          & 5.2           & 7.0           & 14.9          & 7.2           \\
    KeyDiff            & 11.5                                & 8.0                                      & 49.1                                        & 50.0          & 11.3          & 20.2          & 33.3          & 11.3          \\
    Expected Attention & 37.5                                & 38.0                                     & 21.9                                        & 22.8          & 9.3           & 6.1           & 34.2          & 13.4          \\
    LagKV              & 9.0                                 & 28.5                                     & 47.4                                        & 33.3          & 9.3           & 21.9          & 17.5          & 12.4          \\
    \multicolumn{9}{@{}l}{\textit{Query-dependent eviction}}                                                                                                                                                                          \\
    H2O                & 32.5                                & 38.5                                     & 57.0                                        & 55.3          & 17.5          & 26.3          & 61.4          & 12.4          \\
    SnapKV             & 32.0                                & 36.5                                     & 30.7                                        & 17.5          & 8.2           & 21.1          & 13.2          & 9.3           \\
    RocketKV           & 20.5                                & 35.5                                     & 35.1                                        & 16.7          & 11.3          & 25.4          & 18.4          & 12.4          \\
    \midrule
    MEMENTO            & \textbf{51.0}                       & \textbf{48.5}                            & \textbf{83.3}                               & \textbf{75.4} & \textbf{18.6} & \textbf{64.0} & \textbf{76.3} & \textbf{20.6} \\
    \bottomrule
  \end{tabular}
\end{table}

\begin{table}[t]
  \centering
  \footnotesize
  \setlength{\tabcolsep}{5pt}
  \renewcommand{\arraystretch}{0.87}
  \caption{\textbf{SWE-bench Verified.} Muse-Glimmer-30B, 200 instances, $M=8192$. Resolved: \% (count); the next three columns count how sessions end, by a submitted patch, at the context limit or at the 250-step limit; Steps: median LLM calls per session. Bold: best eviction method. Table~\ref{tab:swe-full} adds Qwen3.8-27B and Qwen3-8B.}
  \label{tab:swe}
  \begin{tabular}{@{}lccccc@{}}
    \toprule
    Method             & Resolved            & Submitted    & Context limit & Step limit  & Steps       \\
    \midrule
    Full KV cache      & 73.5 (147)          & 199          & 0             & 1           & 74          \\
    \midrule
    Expected Attention & 65.0 (130)          & 164          & 10            & 26          & 87          \\
    MEMENTO            & \textbf{71.5 (143)} & \textbf{189} & \textbf{1}    & \textbf{10} & \textbf{74} \\
    \bottomrule
  \end{tabular}
\end{table}

MEMENTO outperforms the eviction baselines on every benchmark with Muse-Glimmer-30B and Qwen3.8-27B (Tables~\ref{tab:bcp} and~\ref{tab:swe}). With Muse-Glimmer-30B it stays within 4 points of the full cache on BrowseComp-Plus and SWE-bench Verified, at 12\% and 23\% of the full-attention cache. The baselines score a token by static statistics or by the attention of the queries seen so far, so they keep what the agent needs now. Each benchmark shows what this costs when the agent needs a token later.

\noindent\textbf{BrowseComp-Plus.}
MEMENTO answers 51.0\% of the queries with Muse-Glimmer-30B, against 55.0\% with the full cache and 37.5\% for the strongest baseline, Expected Attention. With Qwen3.8-27B it answers 48.5\%, against 58.0\% and 38.5\% for H2O.
A retrieved document often matters only many searches later, when a new search or step of reasoning draws on it. Key and value statistics do not tell which documents those are (Table~\ref{tab:ev-relational}), and attention-based scores reflect only the queries seen so far, so a document that only a later step will draw on scores low and is evicted. The reread queries, not the mean merge, make the difference: given the same merge, H2O and SnapKV reach at most 39.0\% and 46.0\% (Table~\ref{tab:reread-mean}).

\noindent\textbf{$\tau^2$-bench.}
MEMENTO outperforms the eviction baselines in all six columns and matches the full cache on Muse-Glimmer-30B retail (83.3\%). On retail and telecom it leads H2O, the strongest baseline in five of the six columns, by 15 to 38 points. In this setting, the agent needs the rules that the customer's requests trigger: the policy, the tool schemas and, on banking, the reference documents. They sit in a first prompt that exceeds the budget on all but 4 of the 325 tasks, so every method evicts from it during prefill, before any request arrives, and what it drops is gone for the whole task. SnapKV and RocketKV score by the attention of only the last 32 or 128 prompt tokens, so a rule survives only if the end of the prompt attends to it. H2O accumulates the attention of every prompt token, so a rule the rest of the prompt refers to survives, which makes it the strongest baseline. MEMENTO rereads the prompt chunk by chunk and keeps a rule that many of its chunks attend to.

\noindent\textbf{SWE-bench Verified.}
MEMENTO resolves 71.5\% of the instances, against 73.5\% with the full cache and 65.0\% for Expected Attention, the strongest baseline on BrowseComp-Plus with this model. The agent reads the file the fix touches at a median step 3 and refers to it in its reasoning and commands until it submits the patch, about 70 steps later, while its own output and the output of its commands pile up behind it. Expected Attention predicts attention from the statistics of recent queries, so a part of the file is kept only while the current step attends to it, and is evicted between the steps that need it. Its sessions run a median of 87 steps, against 74 with the full cache, and 18\% of them reach the step or context limit without a patch. MEMENTO rereads the agent's reasoning and commands, which refer back to the file, so the rereads attend to the file and it is retained: its sessions take the full cache's median of 74 steps.

\subsection{Speed and Memory}
\label{sec:exp-speed}

Decoding is memory-bound. Each step reads the model's weights and the KV cache of every request in the batch, and produces one token per request. The weights are read once per step, however many requests share it, so a step that serves more requests produces more tokens at almost the same cost. How many requests fit in a batch is limited by the GPU memory their KV takes. Under full attention, the KV of a request grows with its length. Under MEMENTO, it stops growing once the request holds $M$ entries per head. At the same memory, MEMENTO therefore fits more requests in a batch.

\noindent\textbf{Throughput under a memory budget.}
We cap the whole process at 24~GiB, Qwen3-8B's weights included. Each request is a single turn of 28.7k tokens: a 150-token prompt followed by 28.6k generated tokens. Under full attention, the KV of one request reaches 3.9~GiB, and only one request fits. Under MEMENTO, the KV of a request is capped at 0.63~GiB, and six fit; a seventh exceeds the budget. The six requests share every decoding step and together decode at $4.2\times$ the throughput of the single full-cache request, at the same peak memory (Appendix Table~\ref{tab:speed-attrib}).

\noindent\textbf{What the rereads cost.}
At this budget any bounded cache fits six requests, so bounded caches differ in throughput only by what their scoring costs. StreamingLLM scores nothing and is therefore the fastest a bounded cache can be: $4.8\times$ the full cache. MEMENTO reaches $4.2\times$, 87\% of that (Appendix Table~\ref{tab:speed-attrib}). The gap is small because each reread token runs inside the decode forward of a step. The step then processes one more token per request, and since it is memory-bound, that token costs little: the step takes 7.7~ms, against 6.6~ms for StreamingLLM. The same rereads cost more when they run at other times. As a second forward at every step, they nearly double the step, to 13.0~ms, and throughput falls to $2.5\times$. Rereading a whole chunk in one forward once it is complete keeps the typical step short, but the whole batch waits at every chunk boundary. When the six requests start at different times, as in serving, these waits add up, and rereading inside the decode forward is 28\% faster.

\subsection{Ablations}
\label{sec:exp-ablation}

Each ablation changes one part of MEMENTO and holds the rest fixed, on Muse-Glimmer-30B at the default setting unless stated otherwise. Appendix~\ref{app:ablations} adds reader versus writer attention and the prefill reread.

\begin{figure}[t]
  \centering
  \includegraphics[width=\linewidth]{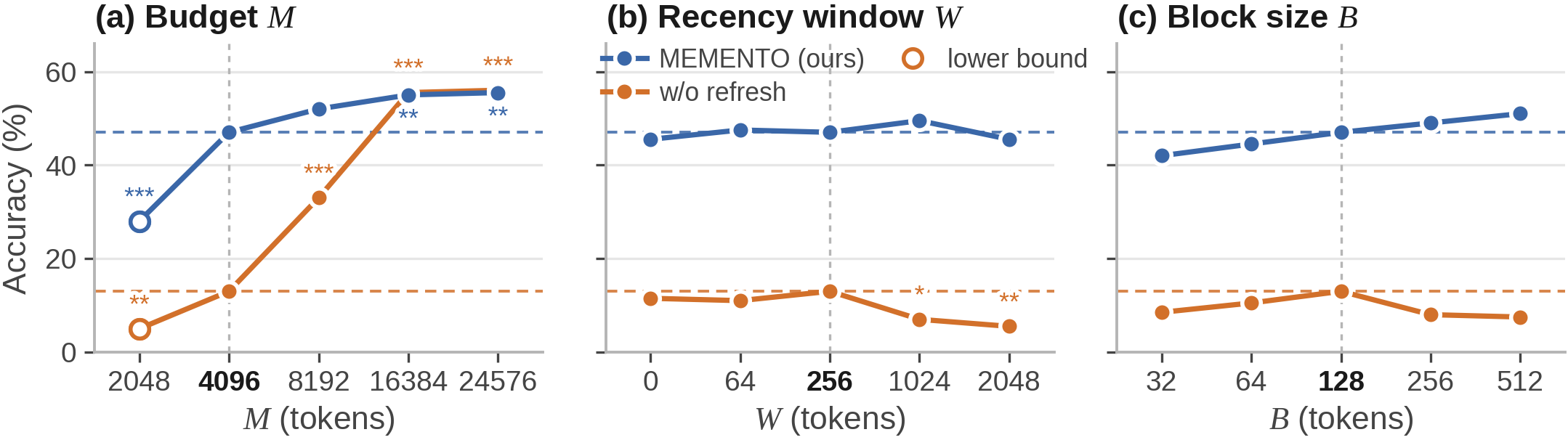}
  \caption{\textbf{Budget, window and block size.} Muse-Glimmer-30B on BrowseComp-Plus, one knob varied at a time around the default (bold tick), for MEMENTO and for the no-refresh rule; dashed lines: each rule at the default, re-run inside the sweep. Stars: settings whose gap to that re-run is clearly beyond the test set's noise, more stars for a larger gap; hollow markers are lower bounds.}
  \label{fig:hpsweep}
\end{figure}

\noindent\textbf{Budget, window and block size.}
MEMENTO's accuracy follows the budget $M$ and is insensitive to the recency window $W$ and the block size $B$ (Figure~\ref{fig:hpsweep}). As $M$ grows from 4096 to 16384, MEMENTO rises from 47.0\% (the default, re-run inside the sweep) to 55.0\%, the accuracy of the full cache. The no-refresh rule, which scores each KV only by the reread of its own chunk, reaches 13.0\% at $M{=}4096$ and catches up with MEMENTO only at $M{=}16384$, where the budget keeps nearly every KV: \textbf{the later rereads are what let a small budget suffice.} Since neither $W$ nor $B$ moves accuracy, $B$ can be set for speed alone: scoring takes 8.2 minutes per query at $B{=}32$, against 6.3 at $B{=}512$.

\begin{table}[t]
  \centering
  \footnotesize
  \setlength{\tabcolsep}{4pt}
  \renewcommand{\arraystretch}{0.95}
  \caption{\textbf{Score rule.} BrowseComp-Plus accuracy and SWE-bench Verified resolved rate (\%) when \textsc{CommitRecall} merges the credits of successive rereads by another rule: \emph{own} is the credit from the reread of the KV's own chunk, $\mathrm{later}_1,\dots,\mathrm{later}_k$ the credits of the $k$ later rereads that saw it, and $n=k+1$. Bold: best rule per column.}
  \label{tab:score-rule}
  \begin{tabular}{@{}llcc@{}}
    \toprule
    Merge rule             & Score after $k$ later rereads                                                       & BrowseComp-Plus & SWE-bench Verified \\
    \midrule
    Full KV cache          & --                                                                                  & 55.0            & 73.5               \\
    \midrule
    Mean (MEMENTO)         & $(\mathrm{own} + \sum \mathrm{later})/n$                                            & \textbf{51.0}   & \textbf{71.5}      \\
    Own$/n$ + sum of later & $\mathrm{own}/n + \sum \mathrm{later}$                                              & 49.0            & 50.0               \\
    Sum                    & $\mathrm{own} + \sum \mathrm{later}$                                                & 43.5            & 43.0               \\
    EMA ($\gamma{=}0.9$)   & $\gamma^{k}\,\mathrm{own} + (1-\gamma)\sum_{m=1}^{k}\gamma^{k-m}\,\mathrm{later}_m$ & 33.5            & 68.0               \\
    Max                    & $\max(\mathrm{own}, \mathrm{later}_1, \dots, \mathrm{later}_k)$                     & 18.5            & 49.0               \\
    No-refresh (own only)  & $\mathrm{own}$                                                                      & 12.0            & 39.5               \\
    Own + mean of later    & $\mathrm{own} + \frac{1}{k}\sum \mathrm{later}$                                     & 10.0            & 44.5               \\
    Own$/n$                & $\mathrm{own}/n$                                                                    & 8.0             & 57.0               \\
    \bottomrule
  \end{tabular}
\end{table}

\noindent\textbf{How rereads are merged.}
Table~\ref{tab:score-rule} replaces the mean of \textsc{CommitRecall} with seven other rules for merging the credits of successive rereads. The mean is the best rule on both benchmarks, and no other rule comes within 4 points of the full cache on either. At the median, the own credit is about 140 times a later credit (0.19 against 0.0013), and the other rules fail in one of two ways. The maximum, own plus the mean of later credits, and no-refresh keep the own credit at full size, so later credits barely move a score; they reach 10.0\% to 18.5\% on BrowseComp-Plus. The sum, and own$/n$ plus the sum, let a score grow with the number of rereads, so the oldest entries score highest; they fall 28.5 and 21.5 points below the mean on SWE-bench Verified. The mean puts all credits on one scale and avoids both.

\begin{table}[t]
  \centering
  \footnotesize
  \setlength{\tabcolsep}{3.5pt}
  \renewcommand{\arraystretch}{0.9}
  \caption{\textbf{Per-head versus global allocation.} BrowseComp-Plus accuracy and $\tau^2$-bench pass$^1$ (\%), $M=4096$ per head on average: per-head keeps exactly $M$ entries in every KV head, global spends the same total under one threshold across layers and heads. Bold: best method per column. The global rows of MEMENTO, H2O and RocketKV and the per-head row of Expected Attention are those of Table~\ref{tab:bcp}.}
  \label{tab:allocation}
  \begin{tabular}{@{}ll cccc cccc@{}}
    \toprule
                       &            & \multicolumn{4}{c}{Muse-Glimmer-30B} & \multicolumn{4}{c@{}}{Qwen3.8-27B}                                                                                                 \\
    \cmidrule(lr){3-6} \cmidrule(l){7-10}
    Method             & Allocation & BCP                                  & retail                             & telecom       & banking       & BCP           & retail        & telecom       & banking       \\
    \midrule
    MEMENTO            & per-head   & 44.5                                 & 79.8                               & 68.4          & 14.4          & 45.0          & 53.5          & 71.1          & 17.5          \\
    MEMENTO            & global     & \textbf{51.0}                        & \textbf{83.3}                      & \textbf{75.4} & \textbf{18.6} & \textbf{48.5} & \textbf{64.0} & \textbf{76.3} & \textbf{20.6} \\
    \midrule
    H2O                & per-head   & 31.0                                 & 51.8                               & 55.3          & 13.4          & 40.0          & 32.5          & 59.6          & 13.4          \\
    H2O                & global     & 32.5                                 & 57.0                               & 55.3          & 17.5          & 38.5          & 26.3          & 61.4          & 12.4          \\
    Expected Attention & per-head   & 37.5                                 & 21.9                               & 22.8          & 9.3           & 38.0          & 6.1           & 34.2          & 13.4          \\
    Expected Attention & global     & 37.5                                 & 28.1                               & 24.6          & 10.3          & 41.5          & 16.7          & 32.5          & 14.4          \\
    RocketKV           & per-head   & 28.5                                 & 35.1                               & 17.5          & 10.3          & 33.0          & 20.2          & 21.9          & 9.3           \\
    RocketKV           & global     & 20.5                                 & 35.1                               & 16.7          & 11.3          & 35.5          & 25.4          & 18.4          & 12.4          \\
    \bottomrule
  \end{tabular}
\end{table}

\noindent\textbf{Scoring versus allocation.}\label{sec:exp-allocation}
Table~\ref{tab:allocation} runs MEMENTO with a fixed per-head budget, and Expected Attention, H2O and RocketKV with both allocations. With a fixed per-head budget, MEMENTO still leads every per-head baseline in all eight columns, so its margin comes from the score. The global threshold adds 3.1 to 10.5 points to MEMENTO in every column, while its effect on the baselines has no consistent sign: a recall credit is an attention probability and is comparable across heads, while the baselines' scores have a different scale in each head.

\section{Related Work}
\label{sec:related_work}

\noindent\textbf{KV cache eviction.}
Most training-free methods score entries by the attention of the current query
or a recent window. H2O keeps accumulated heavy hitters \citep{zhang2023h2o},
TOVA treats the bounded cache as a recurrent memory \citep{oren2024transformers},
SnapKV scores the prompt with a trailing observation window \citep{li2024snapkv},
RocketKV uses that window as a coarse filter before a sparse read at every decoding step \citep{behnam2025rocketkv},
and PyramidKV and Ada-KV reallocate the budget across layers and heads
\citep{cai2024pyramidkv,feng2025adakv}. When compression repeats across turns,
these scores specialize the cache to the requests already seen
(Section~\ref{sec:theory}); Section~\ref{sec:exp-main} shows this end to end for SnapKV and RocketKV. Query-agnostic scores avoid this: StreamingLLM keeps
attention sinks and a recent window \citep{xiao2024efficient}, KeyDiff scores
keys by their geometric distinctiveness \citep{park2025keydiff}, LagKV by
lag-relative statistics \citep{liang2025lagkv}, and Expected Attention estimates
the attention of future queries in closed form \citep{devoto2025expected}. None
of them tests whether attention reaches an entry, and benchmarks find that both
families of eviction readily fail on long-context tasks \citep{yuan2024kv}.

\noindent\textbf{KVzip.}
Closest to MEMENTO, KVzip scores entries by the attention of a context
reconstruction pass \citep{kim2025kvzip}. It scores once, at
prefill, so it does not cover context that arrives during decoding, and each
entry only by the reconstruction of its own chunk; MEMENTO rereads every new
chunk and averages the credit of every reread that sees an entry. FastKVzip
\citep{kim2026fastkvzip} trains a gate to predict KVzip's scores and can evict
during decoding, yet it falls far behind the training-free
MEMENTO on BrowseComp-Plus and SWE-bench Verified (Appendix~\ref{app:fastkvzip}).

\noindent\textbf{Other directions.}
Quest, MInference and SOCKET select entries per query from a full cache
\citep{tang2024quest,jiang2024minference,joshi2026socket}, KIVI quantizes entries
\citep{liu2024kivi}, and serving systems and agent memories manage context in
blocks or text segments
\citep{kwon2023efficient,zheng2024sglang,packer2023memgpt}; see
Appendix~\ref{app:related-work}.

\section{Conclusion}
\label{sec:conclusion}

We argued that a bounded KV cache for multi-turn inference should keep what
the model can recall, not merely what seem currently important, and introduced MEMENTO,
a training-free eviction method that rereads each completed chunk to score
cached entries by whether future attention actually reaches them, at $1+\epsilon$
forwards per decoding step. On every benchmark we run with
Muse-Glimmer-30B and Qwen3.8-27B, MEMENTO is the strongest eviction method, and with
Muse-Glimmer-30B it nearly matches the full KV cache on BrowseComp-Plus and
SWE-bench Verified with 12\% and 23\% of full-attention KV cache.

\bibliographystyle{plainnat}
\bibliography{ref}

\appendix
\setcounter{topnumber}{3}
\renewcommand{\topfraction}{0.85}
\renewcommand{\textfraction}{0.1}
\section{Prefill and Turn Boundaries}
\label{app:algorithms}

Algorithm~\ref{alg:memento-decode} covers the decoding steps of a turn. A session runs
Algorithm~\ref{alg:memento-prefill} once on the first prompt $P$, then alternates
Algorithm~\ref{alg:memento-decode} with Algorithm~\ref{alg:memento-turn} at each turn boundary,
where the returned input $X$ (a user message, a tool result or the forced-answer directive) enters the
cache. Both reuse \textsc{StartReread}, $\mathrm{Reread}.\textsc{nextToken}$,
\textsc{CommitRecall} and \textsc{Evict} from Algorithm~\ref{alg:memento-decode}. We write
$f(x;\mathcal{K})$ for a forward of $f$ on the tokens $x$ that attends to the cache
$\mathcal{K}$ and the causal prefix of $x$ and appends the KV of $x$ to $\mathcal{K}$;
$f(P)$ starts from an empty cache.

\noindent\textbf{Turn boundaries.}
At a turn boundary no decoding token is available either, so the reread in flight and the
queued chunks are completed with forwards of their own, and eviction runs once after they
commit. The returned input is then prefilled without a re-fed token or an eviction, and its
complete $B$-token chunks are queued for rereading during the next turn. $\mathrm{Buffer}$
stays protected and may span turn boundaries until it fills. The returned input is
deliberately not scored before the turn's first token: that would put its rereads on the
first-token latency, whereas riding on the decode steps and the turn-boundary drain does
the same work off that path, and the drain can overlap the tool call.

\noindent\textbf{Outstanding rereads.}
An input of $k$ chunks needs $kB$ decoding steps to be scored, and the chunks
the turn does not reach are scored at the next turn boundary. The cache
therefore exceeds the budget from the input until the next \textsc{CommitRecall}, and that
eviction takes the whole excess from entries that are already scored; if the protected
entries alone reach the budget, eviction is deferred until the next turn boundary.

\begin{algorithm}[h]
  \caption{MEMENTO \textsc{Prefill}: run once on the first prompt.}
  \label{alg:memento-prefill}
  \begin{algorithmic}[1]
    \REQUIRE model $f$; first prompt $P$; prefill chunk $B_0$; protected prefix $P_{\mathrm{prot}} \subseteq P$
    \ENSURE live cache $\mathcal{C}$; $\mathrm{score}$; $\mathrm{count}$; empty stream state
    \STATE $\mathcal{C} \leftarrow f(P)$;\; $\mathrm{count}_i \leftarrow 0$ for $i \in P$
    \FOR{each $B_0$-token chunk of $P$, in order}
    \STATE \textsc{StartReread}$(\mathrm{chunk})$
    \STATE $\mathrm{batch} \leftarrow \big[\,\mathrm{Reread}.\textsc{nextToken}() \;\text{for}\; \mathrm{Reread.pos} = 1,\dots,B_0\,\big]$
    \STATE $\big[a_1,\dots,a_{B_0}\big] \leftarrow f(\mathrm{batch})$
    \STATE $\mathrm{Reread.credit}_x \leftarrow \max_{r} a_{r,x}$ for all $x \in \mathcal{C}_{\le \mathrm{Reread.end}}$
    \STATE \textsc{CommitRecall}$()$
    \ENDFOR
    \STATE $\mathrm{score}_i \leftarrow +\infty$ for all $i \in P_{\mathrm{prot}}$;\quad \textsc{Evict}$()$
    \STATE $\mathrm{Pending} \leftarrow \emptyset$;\; $\mathrm{Buffer} \leftarrow [\,]$;\; $\mathrm{Reread} \leftarrow \textsc{none}$
  \end{algorithmic}
\end{algorithm}

\begin{algorithm}[h]
  \caption{MEMENTO \textsc{TurnBoundary}: run once when a turn's returned input $X$ arrives.}
  \label{alg:memento-turn}
  \begin{algorithmic}[1]
    \REQUIRE returned input $X$ (user message, tool result or forced-answer directive); chunk size $B$; state $(\mathcal{C},\, \mathrm{score},\, \mathrm{count},\, \mathrm{Pending},\, \mathrm{Buffer},\, \mathrm{Reread})$
    \STATE \texttt{\# no real tokens left to ride on, so each reread takes a forward of its own}
    \WHILE{$\mathrm{Reread} \neq \textsc{none}$ \textbf{or} $\mathrm{Pending} \neq \emptyset$}
    \STATE \textbf{if} $\mathrm{Reread} = \textsc{none}$ \textbf{then} \textsc{StartReread}$(\mathrm{Pending}.\mathrm{pop}())$
    \STATE $\mathrm{batch} \leftarrow \big[\,\mathrm{Reread}.\textsc{nextToken}() \;\text{for the re-feed positions left in}\; \mathrm{Reread.chunk}\,\big]$
    \STATE $\big[a_r\big]_r \leftarrow f(\mathrm{batch})$
    \STATE $\mathrm{Reread.credit}_x \leftarrow \max\big(\mathrm{Reread.credit}_x,\, \max_r a_{r,x}\big)$ for all $x \in \mathcal{C}_{\le \mathrm{Reread.end}}$
    \STATE \textsc{CommitRecall}$()$
    \ENDWHILE
    \STATE \textbf{if} any reread committed above \textbf{then} \textsc{Evict}$()$
    \STATE \texttt{\# return prefill: no re-fed token, no eviction}
    \STATE $\mathcal{C} \leftarrow f(X;\mathcal{C})$;\; $\mathrm{count}_i \leftarrow 0$ for $i \in X$
    \STATE $\mathrm{Buffer}.\mathrm{append}(X)$;\; move every full $B$-token prefix of $\mathrm{Buffer}$ into $\mathrm{Pending}$
  \end{algorithmic}
\end{algorithm}

\FloatBarrier
\section{Full Theoretical Analysis}
\label{app:theory}

This appendix gives the complete analysis summarized in
Section~\ref{sec:theory}: the formal setup and statements
(Appendix~\ref{app:theory-setup}), the geometry of retrieval cells
(Appendix~\ref{app:theory-cells}), the witness lemma
(Appendix~\ref{app:theory-witness}), the proof of
Proposition~\ref{prop:geometric-recall} and its corollary
(Appendix~\ref{app:theory-stability}), the proof of
Theorem~\ref{thm:query-shift-advantage}
(Appendix~\ref{app:theory-main}), and the multi-turn argument
(Appendix~\ref{app:theory-multiturn}). Throughout, we analyze one layer
and one head, with fixed query and KV representations at each reference
cache, and use the notation of
Eqs.~(\ref{eq:geometry-attention})--(\ref{eq:witnessed-region}).

\subsection{Setup and Main Results}
\label{app:theory-setup}

\noindent\textbf{Retrieval cells.}
Let $I=\{1,\ldots,N\}$ index the original entries of a reference cache,
with
\begin{equation}
  \ell_i(q)=\frac{q^\top k_i}{\sqrt d},\qquad
  \alpha_i(q)=\frac{e^{\ell_i(q)}}{\sum_{j\in I}e^{\ell_j(q)}},\qquad
  o(q)=\sum_{i\in I}\alpha_i(q)v_i.
  \label{eq:geometry-attention}
\end{equation}
The retrieval cell of entry $i$ is the set of queries it wins under
Eq.~(\ref{eq:geometry-attention}),
\begin{equation}
  \mathcal{C}_i=\{q:\ell_i(q)\geq\ell_j(q)\ \text{for all }j\in I\}.
  \label{eq:retrieval-cell}
\end{equation}
The cells in Eq.~(\ref{eq:retrieval-cell}) are power cells with sites $k_i$ and weights $\|k_i\|_2^2$
\citep{aurenhammer1987power}, whose facet adjacency forms a weighted
Delaunay graph (Appendix~\ref{app:theory-cells}). MEMENTO never builds
this graph; its scores implicitly retain a subset of its cells.

\noindent\textbf{Rereading as witnessing.}
For a scored entry $i$, let $\mathcal{R}_i$ contain the reread queries
generated from its own chunk, and let $\mathcal{J}_r$ be the visible
support at reread step $r$ (the frozen original cache plus the causal
auxiliary prefix). The attention of a reread query and the
\emph{own-reread credit} of $i$ are
\begin{equation}
  p_r(i)=\frac{\exp(\ell_i(q_r^{\mathrm{rep}}))}
  {\sum_{j\in\mathcal{J}_r}\exp(\ell_j(q_r^{\mathrm{rep}}))},
  \qquad s_i^{\mathrm{own}}=\max_{r\in\mathcal{R}_i}p_r(i).
  \label{eq:geometric-replay-score}
\end{equation}
Fix a commit, that is, one reference cache state. As in
Definition~\ref{def:score}, let $\mathcal{T}_i$ be the committed rereads
that attended to $i$ (its own reread and every later one), let
$n_i=|\mathcal{T}_i|\geq1$ (the $\mathrm{count}_i$ of
Eq.~(\ref{eq:stream-score})), and let $c_i^{(u)}\geq0$ be the credit that
reread $u\in\mathcal{T}_i$ gives $i$, so that the own reread contributes
$s_i^{\mathrm{own}}$. The implemented score is the running mean of
Eq.~(\ref{eq:stream-score}),
\begin{equation}
  s_i=\frac{1}{n_i}\sum_{u\in\mathcal{T}_i}c_i^{(u)}
  \;\geq\;\frac{s_i^{\mathrm{own}}}{n_i},
  \label{eq:mean-lower-bound}
\end{equation}
where the inequality uses only that credits are attention probabilities
and hence non-negative.
With eviction threshold $\tau$ (the lowest score retained at this
commit by the top-$K$ rule of Definition~\ref{def:evict}, which is shared
by all layers and heads) and protected set $P$ (which includes the
recency window and the entries not yet reread), define the retained
set and the set of strongly witnessed cells,
\begin{equation}
  \begin{aligned}
    S_\tau & =P\cup\{i\in I\setminus P:s_i\geq\tau\},             \\
    W_\tau & =P\cup\{i\in I\setminus P:\exists r\in\mathcal{R}_i,
    \ q_r^{\mathrm{rep}}\in\mathcal{C}_i,\ p_r(i)\geq n_i\,\tau\}.
  \end{aligned}
  \label{eq:replay-witnesses}
\end{equation}
In Eq.~(\ref{eq:replay-witnesses}), $W_\tau\subseteq S_\tau$: by
Eq.~(\ref{eq:mean-lower-bound}), a witness of strength at least
$n_i\tau$ gives $s_i\geq s_i^{\mathrm{own}}/n_i\geq\tau$. At the entry's
own reread, $n_i=1$ and any witness of strength $\tau$ suffices; later,
the required strength grows with the number of rereads averaged, so a
stronger witness secures a longer retention
(Corollary~\ref{cor:retention-horizon}). A logit margin at the reread
query certifies a witness (Lemma~\ref{lem:replay-witness-margin}). For
$\gamma>0$, the region of future queries covered with margin is
\begin{equation}
  \Omega_{\tau,\gamma}=\bigcup_{i\in W_\tau}\mathcal{C}_i^\gamma,
  \qquad
  \mathcal{C}_i^\gamma=
  \{q:\ell_i(q)-\ell_j(q)\geq\gamma\ \text{for all }j\neq i\}.
  \label{eq:witnessed-region}
\end{equation}
A future query in the region of Eq.~(\ref{eq:witnessed-region}) need not resemble its reread
witness; it only needs to land in the same retained cell with margin.

\begin{proposition}[Attention stability on reread-witnessed cells]
  \label{prop:geometric-recall}
  Let $S=S_\tau\neq\emptyset$, $m=|I\setminus S|$, $\|v_i\|_2\leq V$ for
  all $i$, and let $o_S(q)$ be the attention output restricted to $S$.
  For every $q\in\Omega_{\tau,\gamma}$, the winning key is unchanged by
  pruning and
  \begin{equation}
    \|o(q)-o_S(q)\|_2\leq 2V\,
    \frac{m e^{-\gamma}}{1+m e^{-\gamma}}.
    \label{eq:geometric-main-bound}
  \end{equation}
  For any future-query distribution $\mathcal{D}$ with
  $\delta_{\tau,\gamma}=\Pr_{q\sim\mathcal{D}}[q\notin\Omega_{\tau,\gamma}]$,
  \begin{equation}
    \mathbb{E}_{q\sim\mathcal{D}}\|o(q)-o_S(q)\|_2
    \leq2V\left[
      \delta_{\tau,\gamma}+(1-\delta_{\tau,\gamma})
      \frac{m e^{-\gamma}}{1+m e^{-\gamma}}\right].
    \label{eq:geometric-expected-bound}
  \end{equation}
\end{proposition}

Eq.~(\ref{eq:geometric-expected-bound}) separates missing coverage,
$\delta_{\tau,\gamma}$, from the residual softmax tail inside covered
cells, which Eq.~(\ref{eq:geometric-main-bound}) bounds without using any
future query to select $S$ (Corollary~\ref{cor:geometric-domain}; proof in
Appendix~\ref{app:theory-stability}).

\noindent\textbf{Main theorem.}
Condition on a reference history $H_t$ that includes the request at turn
$t$, and let $\mathcal{D}_t$ describe a later query over the fixed
reference cache. The reuse objective is
\begin{equation*}
  \mathcal{L}_t(S)=\mathbb{E}_{q\sim\mathcal{D}_t}
  \big[\|o(q)-o_S(q)\|_2\big].
\end{equation*}
A query-dependent policy selects $S_D$ from current-turn cues, while
MEMENTO selects $S_R=S_\tau$; both keep the same number of entries.

\begin{theorem}[A sufficient condition for lower future-query error]
  \label{thm:query-shift-advantage}
  Let $|S_D|=|S_R|\geq1$ and $\|v_i\|_2\leq V$. Let $\delta_R$ be the
  uncovered probability of $\Omega_{\tau,\gamma}$ under $\mathcal{D}_t$,
  and define
  \begin{equation*}
    e_R=\frac{(|I|-|S_R|)e^{-\gamma}}
    {1+(|I|-|S_R|)e^{-\gamma}},\qquad
    U_R=2V[\delta_R+(1-\delta_R)e_R].
  \end{equation*}
  Suppose that with probability at least $\pi$, a future query has some
  $i=i(q)\notin S_D$ with
  \begin{equation}
    \alpha_i(q)\geq1-\varepsilon_D,\qquad
    \operatorname{dist}\!\left(v_i,
    \operatorname{conv}\{v_j:j\in S_D\}\right)\geq\Delta,
    \label{eq:missed-value-condition}
  \end{equation}
  where $0\leq\varepsilon_D<1$ and $\Delta>0$. With
  $L_D=\pi(\Delta-2V\varepsilon_D)_+$, we have
  $\mathcal{L}_t(S_R)\leq U_R$, $\mathcal{L}_t(S_D)\geq L_D$, and hence
  \begin{equation}
    \boxed{\displaystyle
      U_R<L_D\quad\Longrightarrow\quad
      \mathcal{L}_t(S_R)<\mathcal{L}_t(S_D).}
    \label{eq:query-shift-comparison}
  \end{equation}
\end{theorem}

Here $\pi$ measures future demand for entries that current-query
selection discards, and $\Delta$ in Eq.~(\ref{eq:missed-value-condition})
prevents that demand from being met by
redundant retained values. The reread bound depends on the probability
mass of the covered cells, not their count. The comparison in
Eq.~(\ref{eq:query-shift-comparison}) is conditional (proof and discussion in Appendix~\ref{app:theory-main}): when the current
query accurately predicts future needs, query-dependent selection can win.
The claim is robustness to a shift in retrieval needs, not dominance for
every future-query distribution.

\noindent\textbf{Eviction is irreversible.}
Let $I_t$ be the entry identities introduced by turn $t$ and
$C_t\subseteq I_t$ the retained ones. If turn $t+1$ adds only new
identities $A_{t+1}$ and discarded entries are never recomputed, then
\begin{equation}
  I_{t+1}=I_t\cup A_{t+1},\qquad
  C_{t+1}\subseteq C_t\cup A_{t+1},\qquad
  I_t\setminus C_t\subseteq I_{t+1}\setminus C_{t+1}.
  \label{eq:irreversible-eviction}
\end{equation}
By Eq.~(\ref{eq:irreversible-eviction}), re-running query-dependent
selection at the next turn cannot
recover what an earlier turn evicted, so the per-turn advantage of
Theorem~\ref{thm:query-shift-advantage} accumulates over a session
(Eq.~(\ref{eq:cumulative-advantage}),
Appendix~\ref{app:theory-multiturn}). Rereading aims to make the
selection before this irreversible step better suited to future reuse.

\subsection{Attention Cells and Their Delaunay Dual}
\label{app:theory-cells}

Queries and keys include their positional transformations. Inside the
retrieval cell $\mathcal{C}_i$ of Eq.~(\ref{eq:retrieval-cell}), entry
$i$ maximizes attention. The identity
\begin{equation*}
  \|q-k_i\|_2^2-\|k_i\|_2^2=\|q\|_2^2-2q^\top k_i
\end{equation*}
shows that these are power cells with sites $k_i$ and weights
$w_i=\|k_i\|_2^2$~\citep{aurenhammer1987power}. Equal-norm keys give the
ordinary Voronoi case. Equivalently, the cells are the normal cones of
the key convex hull; only its exposed vertices have full-dimensional
retrieval cells, assuming distinct keys.

We use the \emph{weighted Delaunay adjacency graph} whose vertices are
full-dimensional cells and whose edges connect cells sharing a facet.
An edge identifies two keys that exchange the winning role across a
retrieval boundary. This definition leaves degeneracies untriangulated:
the dot-product cells are cones meeting at the origin, so an arbitrary
Delaunay triangulation would introduce unnecessary choices.
MEMENTO does not construct this graph. Its scores select entries witnessed
by rereading, thereby retaining a subset of its retrieval regions. Entries
with lower-dimensional cells may still receive softmax mass and are not
assumed harmless to remove.

\subsection{Rereading as Geometric Witnessing}
\label{app:theory-witness}

In the credits of Eq.~(\ref{eq:geometric-replay-score}), the reference
cache and the reread support $\mathcal{J}_r$ may differ, but shared
original keys retain their representations. For grouped-query attention,
$r$ also ranges over the query heads sharing the KV head.

The inclusion $W_\tau\subseteq S_\tau$ in
Eq.~(\ref{eq:replay-witnesses}) is immediate: if some
$r\in\mathcal{R}_i$ has $p_r(i)\geq n_i\,\tau$, then
$s_i\geq s_i^{\mathrm{own}}/n_i\geq p_r(i)/n_i\geq\tau$ by
Eq.~(\ref{eq:mean-lower-bound}). Every sufficiently strong cell witness
therefore ensures retention. The strength of the witness determines
for how long.

\begin{corollary}[Retention horizon of a witness]
  \label{cor:retention-horizon}
  Let $i\notin P$ have own-reread credit $s_i^{\mathrm{own}}\geq\tau$, and
  suppose the eviction threshold is at most $\tau$ at the commits
  considered. Then $i$ is retained at every commit at which the number of
  rereads in $\mathcal{T}_i$ that give $i$ credit below $\tau$ is at most
  $s_i^{\mathrm{own}}/\tau-1$. In particular, $i$ is retained for at least
  $\lfloor s_i^{\mathrm{own}}/\tau\rfloor-1$ rereads after its own,
  whatever their credits, and a later reread that gives $i$ credit at
  least $\tau$ does not shorten this horizon.
\end{corollary}
\begin{proof}
  Let $w$ be the number of rereads in $\mathcal{T}_i$ with credit below
  $\tau$ at such a commit; $w$ is non-decreasing over commits, so the
  condition also held at every earlier commit. The own reread contributes
  $s_i^{\mathrm{own}}-\tau$ to $\sum_{u\in\mathcal{T}_i}(c_i^{(u)}-\tau)$,
  each of the $w$ weak rereads contributes at least $-\tau$, and every
  other reread contributes a non-negative amount. Hence
  $n_i(s_i-\tau)\geq s_i^{\mathrm{own}}-\tau-w\tau\geq0$, so $s_i\geq\tau$
  and $i$ is retained.
\end{proof}
In the terms of Section~\ref{sec:method}, every later reread is a new
retrieval cue that measures again whether $i$ can still be recalled: a
strongly witnessed entry is protected while later cues are collected,
and cues that recall it again extend its retention. The mean thus keeps
the score a per-reread recall strength. This viewpoint is related to geometric witnessing
\citep{desilva2004witness}, without asserting that rereading reconstructs a
Delaunay complex. The following lemma gives a checkable condition under
which a reread query is a strong witness.

\begin{lemma}[A margin certifies a retained witness]
  \label{lem:replay-witness-margin}
  Suppose $q_r^{\mathrm{rep}}\in\mathcal{C}_i$, $r\in\mathcal{R}_i$, and
  $\ell_i(q_r^{\mathrm{rep}})-\ell_j(q_r^{\mathrm{rep}})\geq\eta$
  for every $j\in\mathcal{J}_r\setminus\{i\}$, where $\eta\geq0$.
  Writing $n_r=|\mathcal{J}_r|$, we have
  \begin{equation*}
    s_i^{\mathrm{own}}\geq p_r(i)\geq\frac{1}{1+(n_r-1)e^{-\eta}}.
  \end{equation*}
  Thus $i\in W_\tau$ whenever $n_i\tau$ does not exceed this lower bound.
\end{lemma}
\begin{proof}
  Divide numerator and denominator of $p_r(i)$ by
  $\exp(\ell_i(q_r^{\mathrm{rep}}))$ and bound each of the other $n_r-1$
  terms by $e^{-\eta}$.
\end{proof}
The margin condition includes auxiliary keys. A winning key among the
original entries alone need not have a high reread probability, because
auxiliary entries also contribute to the denominator.

\subsection{Stability on Witnessed Cells}
\label{app:theory-stability}

A future query in the covered region $\Omega_{\tau,\gamma}$ of
Eq.~(\ref{eq:witnessed-region}) need not be close to its reread witness;
it only needs to visit the same retained cell with adequate margin.
The margin accounts for softmax contributions from competing keys,
including those near Delaunay boundaries.

\noindent\textbf{Proof of Proposition~\ref{prop:geometric-recall}.}
For $q\in\Omega_{\tau,\gamma}$, some $i^*\in W_\tau\subseteq S$
has a logit at least $\gamma$ above every competitor. It is therefore the
unique maximizer both before and after pruning. Set
$Z_E=\sum_{j\in E}e^{\ell_j(q)}$ and
$Z_S=\sum_{j\in S}e^{\ell_j(q)}$. The margin gives
\begin{equation*}
  \frac{Z_E}{Z_S}\leq m e^{-\gamma},\qquad
  \mu_E:=\sum_{j\in E}\alpha_j(q)
  =\frac{Z_E}{Z_S+Z_E}
  \leq\frac{m e^{-\gamma}}{1+m e^{-\gamma}}.
\end{equation*}
If $E$ is nonempty, let $\bar v_E$ and $\bar v_S$ be the normalized
attention-weighted means on the removed and retained sets. Then
$o=\mu_E\bar v_E+(1-\mu_E)\bar v_S$ and $o_S=\bar v_S$, so
$\|o-o_S\|_2=\mu_E\|\bar v_E-\bar v_S\|_2\leq2V\mu_E$.
If $E$ is empty the error is zero. This proves
Eq.~(\ref{eq:geometric-main-bound}).
Outside $\Omega_{\tau,\gamma}$, both outputs remain convex combinations
of values of norm at most $V$, giving the universal bound $2V$.
Splitting the expectation over the covered region and its complement
proves Eq.~(\ref{eq:geometric-expected-bound}).
\hfill$\square$

\noindent\textbf{Size of the required margin.}
The bound separates missing geometric coverage,
$\delta_{\tau,\gamma}$, from the residual attention tail inside covered
cells. A substantial margin is necessary when many entries are removed:
for $m>0$ and $0<\varepsilon<1$, it suffices that
$\gamma\geq\log(m(1-\varepsilon)/\varepsilon)$ to make the tail at most
$\varepsilon$. Simply preserving the hard-attention winner does not
control diffuse softmax attention near cell boundaries.

\begin{corollary}[Query-agnostic reuse over a covered domain]
  \label{cor:geometric-domain}
  If a future-query domain $\mathcal{Q}$ satisfies
  $\mathcal{Q}\subseteq\Omega_{\tau,\gamma}$, then
  Eq.~(\ref{eq:geometric-main-bound}) holds uniformly over $\mathcal{Q}$
  without using a future query to select $S$.
\end{corollary}
\begin{proof}
  $S=S_\tau$ is computed from reread queries only, and
  Eq.~(\ref{eq:geometric-main-bound}) holds pointwise on
  $\Omega_{\tau,\gamma}\supseteq\mathcal{Q}$.
\end{proof}
This supplies a geometric sufficient condition for reuse across turns:
different requests may activate the same reread-witnessed cells. Coverage
of the future domain is an explicit assumption; repeating token IDs alone
does not establish it. In a streaming cache, each insertion or eviction
changes the cell geometry. The result applies to each reference cache
separately, with its own covered region, and does not assert unchanged
coverage across all subsequent cache states. It bounds a local attention
operation with fixed representations, rather than accumulated changes to
a complete autoregressive trajectory.

\subsection{Proof and Discussion of the Main Theorem}
\label{app:theory-main}

The comparison in Theorem~\ref{thm:query-shift-advantage} holds the
candidate KV representations and retained cardinality fixed, isolating
selection from subsequent trajectory changes. The query-dependent policy
selects $S_D$ using current-turn cues in the history $H_t$; it does not
see the future query drawn from $\mathcal{D}_t$.

\noindent\textbf{Proof of Theorem~\ref{thm:query-shift-advantage}.}
Applying Eq.~(\ref{eq:geometric-expected-bound}) of
Proposition~\ref{prop:geometric-recall} with $S=S_R$ and
$m=|I|-|S_R|$ gives the upper bound $\mathcal{L}_t(S_R)\leq U_R$.
On the specified future-query event,
\begin{equation*}
  \|o(q)-v_i\|_2
  =\left\|\sum_{j\neq i}\alpha_j(q)(v_j-v_i)\right\|_2
  \leq2V(1-\alpha_i(q))\leq2V\varepsilon_D.
\end{equation*}
Since $o_{S_D}(q)$ belongs to the convex hull of retained values,
\begin{equation*}
  \|o(q)-o_{S_D}(q)\|_2
  \geq\operatorname{dist}\!\left(v_i,
  \operatorname{conv}\{v_j:j\in S_D\}\right)-\|o(q)-v_i\|_2
  \geq\Delta-2V\varepsilon_D.
\end{equation*}
Nonnegativity of the error and the event probability yield
$\mathcal{L}_t(S_D)\geq L_D$. Comparing this lower bound with the reread
upper bound proves Eq.~(\ref{eq:query-shift-comparison}).
\hfill$\square$

\noindent\textbf{Scope of the theorem.}
The term $\pi$ captures future demand for entries lost under current-query
selection; $\Delta$ prevents that demand from being met by redundant
retained values. The reread bound depends on the probability mass of its
covered cells, not their count. Since $W_\tau$ is defined at each
commit, so is $\delta_R$; Corollary~\ref{cor:retention-horizon} states for
how long a witnessed cell stays covered. The theorem is conditional:
reread
scores do not automatically minimize $\delta_R$, and a current query that
accurately predicts future needs can favor query-dependent selection.
Thus the claim is robustness to a specified shift in retrieval needs,
not dominance for every future-query distribution.

\subsection{Why Repeating Selection Each Turn Does Not Repair Lost Memory}
\label{app:theory-multiturn}

The last inclusion of Eq.~(\ref{eq:irreversible-eviction}) follows
because an old discarded identity belongs to neither $C_t$ nor
$A_{t+1}$. Re-evaluating the surviving entries under the next query
therefore cannot undo earlier eviction. Newly arriving content can still
supply equivalent information; value separation in
Eq.~(\ref{eq:missed-value-condition}) explicitly rules out that repair
when applying the lower bound.

Theorem~\ref{thm:query-shift-advantage} applies conditionally at any turn
where its assumptions hold. Over a shared sequence of reference histories,
if the conditions hold at each turn with bounds $U_{R,t}$ and $L_{D,t}$,
linearity of expectation gives
\begin{equation}
  \mathbb{E}\sum_t\big[\mathcal{L}_t(S_{D,t})-
    \mathcal{L}_t(S_{R,t})\big]
  \geq\mathbb{E}\sum_t(L_{D,t}-U_{R,t}).
  \label{eq:cumulative-advantage}
\end{equation}
This compares cumulative local reuse error. It does not assert monotonic
error growth or compare independently evolving agent trajectories, whose
future queries and tool results can differ. Repeated query-dependent
selection can make an early retrieval preference persistent through
Eq.~(\ref{eq:irreversible-eviction}); rereading aims to make the selection
before that irreversible step better suited to future reuse.

\section{Additional Experimental Details and Results}
\label{app:experiment}

\subsection{Full Experimental Setup}
\label{app:exp-setup}

\noindent\textbf{Models.}
Table~\ref{tab:models} lists the three models and their decoding settings. The layers that are not evicted still keep what a pending reread needs: while a chunk waits to be reread, the sliding-window layers of Muse-Glimmer-30B keep their rows back to the window before the earliest such chunk, rather than only the newest 2,048, and the linear-attention layers of Qwen3.8-27B keep a copy of their convolution and recurrent state at the end of each such chunk. All accuracy runs use bf16 on NVIDIA B200 GPUs.

\begin{table}[t]
  \centering
  \footnotesize
  \setlength{\tabcolsep}{5pt}
  \renewcommand{\arraystretch}{1.0}
  \caption{\textbf{Models and decoding settings.} $L$: layers whose KV cache grows with the session and is scored and evicted. Every agent samples with its model card's settings and no repetition or presence penalty; YaRN: rope scaling $\times4$ on BrowseComp-Plus and SWE-bench Verified.}
  \label{tab:models}
  \begin{tabular}{@{}lccc@{}}
    \toprule
                                    & Muse-Glimmer-30B \citep{museglimmer2026} & Qwen3.8-27B \citep{qwen38}      & Qwen3-8B \citep{yang2025qwen3} \\
    \midrule
    Full-attention layers $L$       & 13                                       & 16                              & 36                             \\
    Other layers                    & 39 sliding-window (2048)                 & 48 linear (Gated DeltaNet)      & --                             \\
    KV heads                        & 2                                        & 4                               & 8                              \\
    Transformers version            & 5.x                                      & 5.x                             & 4.51                           \\
    Temperature / top-$p$ / top-$k$ & 1.0 / 0.95 / 64                          & 1.0 / 0.95 / 20                 & 0.6 / 0.95 / 20                \\
    Reasoning                       & strength \emph{high}                     & template default (\emph{xhigh}) & thinking mode, YaRN            \\
    Tool calls on SWE-bench         & native tool-call format                  & native tool-call format         & fenced code block (text mode)  \\
    \bottomrule
  \end{tabular}
\end{table}

\noindent\textbf{Benchmarks.}
Table~\ref{tab:protocol} summarizes the three benchmarks, their harnesses and their session statistics.

\noindent\textbf{BrowseComp-Plus.}
We use a fixed random subset of 200 of the 830 queries \citep{chen2025browsecompplus}. The agent's only tool, \texttt{search}, returns the top-5 documents under a Qwen3-Embedding-8B retriever, each cut to its first 512 tokens. A Qwen3-32B judge \citep{yang2025qwen3}, with thinking off, grades the final answer against the gold answer with the grading prompt of the official evaluation script; a query that ends without an answer counts as wrong.

\noindent\textbf{$\tau^2$-bench.}
$\tau^2$-bench \citep{barres2025tau2}, the successor of $\tau$-bench \citep{yao2024taubench}, simulates the customer with GPT-4.1 at temperature 0. We run all 114 retail tasks, the 114 base telecom tasks under the workflow policy, in which the user also acts on their own device, and all 97 banking tasks, with each task's reference documents inlined into the system prompt instead of served by a retrieval tool. The first prompt, with the policy, the tool schemas and these documents, then takes 3.6k to 15.3k tokens. Under pass$^1$ a task passes only if every check in its reward basis holds: the final database state on retail and most banking tasks, the device state on telecom, and, for a minority of tasks, the required actions (20 telecom and 9 banking tasks) or assertions judged by GPT-4.1 (40 retail tasks). A task that runs out of steps or ends in tool errors scores 0.

\noindent\textbf{SWE-bench Verified.}
On SWE-bench Verified \citep{jimenez2024swebench} we run mini-SWE-agent \citep{yang2024sweagent} in each instance's container image, fixed by image ID. A \texttt{bash} command has 60\,s, and an output longer than 10k characters is cut to its head and tail. Qwen3-8B writes each command in a fenced code block (mini-SWE-agent's text mode), since in tool-call mode 7 of its first 13 replies were malformed. The agent submits a \texttt{git diff}, which the official harness tests. A session that reaches 250 LLM calls, three consecutive malformed replies, the context limit or the wall-time limit of Table~\ref{tab:protocol} ends without a patch and is unresolved. Apart from the model's own output, nearly all of the context is the output of commands it chose.

\noindent\textbf{Cache size.}
KV/head is taken at the end of each query on BrowseComp-Plus and averaged over the agent's calls on $\tau^2$-bench. Under eviction it sits slightly above $M$, since entries accumulate between evictions, which run every $B$ tokens, and below $M$ on a few short Qwen3-8B BrowseComp-Plus sessions that never fill the budget.

\begin{table}[t]
  \centering
  \footnotesize
  \setlength{\tabcolsep}{1.5pt}
  \renewcommand{\arraystretch}{1}
  \caption{Benchmarks and harness protocol, three columns per benchmark: Muse-Glimmer-30B, Qwen3.8-27B and Qwen3-8B. Ranges on \mbox{$\tau^2$-bench} span its models and domains.}
  \label{tab:protocol}
  \newlength{\numw}\setlength{\numw}{0.42in}          
  \newlength{\swenw}\setlength{\swenw}{0.45in}        
  \newlength{\triw}\setlength{\triw}{3\numw}\addtolength{\triw}{4\tabcolsep}   
  \newlength{\swew}\setlength{\swew}{3\swenw}\addtolength{\swew}{4\tabcolsep}  
  \newcolumntype{N}{>{\centering\arraybackslash}p{\numw}}        
  \newcolumntype{S}{>{\centering\arraybackslash}p{\swenw}}       
  \newcolumntype{P}{>{\raggedright\arraybackslash}p{\triw}}      
  \newcolumntype{Q}{>{\raggedright\arraybackslash}p{\swew}@{}}   
  \newcommand{\grp}[1]{\addlinespace[3pt]\multicolumn{10}{@{}l}{\textit{#1}}\\[1pt]}
  \newcommand{\rowl}[1]{\hspace{5pt}#1}
  \begin{tabular}{@{}>{\raggedright\arraybackslash}p{1.18in}NNNNNNSSS@{}}
    \toprule
                                                & \multicolumn{3}{c}{BrowseComp-Plus}                                                & \multicolumn{3}{c}{$\tau^2$-bench} & \multicolumn{3}{c@{}}{SWE-bench Verified}                                                                                                                                              \\
    \cmidrule(lr){2-4}\cmidrule(lr){5-7}\cmidrule(l){8-10}
                                                & 30B                                                                                & 27B                                & 8B                                        & 30B                          & 27B                                  & 8B     & 30B                                     & 27B     & 8B      \\
    \midrule
    \grp{Task}
    \rowl{Instances}
                                                & \multicolumn{3}{P}{200 of 830 queries}
                                                & \multicolumn{3}{P}{325 tasks: retail 114, telecom 114, banking 97}
                                                & \multicolumn{3}{Q}{200 of 500, repository-stratified}                                                                                                                                                                                                                                                            \\
    \rowl{Agent's tool}
                                                & \multicolumn{3}{P}{\texttt{search} over 100,195 documents; top-5, 512 tokens each}
                                                & \multicolumn{3}{P}{domain database tools; simulated user (GPT-4.1)}
                                                & \multicolumn{3}{Q}{\texttt{bash} in the instance container}                                                                                                                                                                                                                                                      \\
    \rowl{Input returned per turn}
                                                & \multicolumn{3}{P}{the 5 retrieved documents}
                                                & \multicolumn{3}{P}{a user message or a tool result}
                                                & \multicolumn{3}{Q}{a command's output (file, search, test log)}                                                                                                                                                                                                                                                  \\
    \grp{Session statistics (medians, full KV cache)}
    \rowl{LLM calls}                            & 27                                                                                 & 18                                 & 2                                         & \multicolumn{3}{c}{11--19.5} & 74                                   & 42     & 21                                                          \\
    \rowl{Input per turn (tokens)}              & 1.1k                                                                               & 1.3k                               & 2.9k                                      & \multicolumn{3}{c}{46--220}  & 126                                  & 234    & 140                                                         \\
    \rowl{Final context (tokens)}               & 36k                                                                                & 43k                                & 9.8k                                      & \multicolumn{3}{c}{11k--22k} & 35k                                  & 47k    & 15k                                                         \\
    \rowl{Model-generated share}                & 19\%                                                                               & 39\%                               & 53\%                                      & \multicolumn{3}{c}{27--46\%} & 42\%                                 & 57\%   & 49\%                                                        \\
    \grp{Harness limits}
    \rowl{Tool-call cap$^{\dagger}$}            & 25                                                                                 & 25                                 & --                                        & 25$^{\ddagger}$              & 25$^{\ddagger}$                      & --     & \multicolumn{3}{c@{}}{250 steps$^{\P}$}                     \\
    \rowl{Max tokens per LLM call}              & 16,384                                                                             & 32,768                             & 8,192                                     & 6,144                        & 16,384                               & 6,144  & 8,192                                   & 16,384  & 8,192   \\
    \rowl{Context limit (tokens)}               & 126,000                                                                            & 150,576                            & 126,000                                   & 131,072                      & 131,072                              & 40,960 & 131,072                                 & 131,072 & 131,072 \\
    \grp{\textup{\textsc{Memento}} settings}
    \rowl{Protected prefix $P_{\mathrm{prot}}$} & prompt                                                                             & prompt                             & 4 sinks                                   & \multicolumn{3}{c}{4 sinks}  & \multicolumn{3}{c@{}}{prompt$^{\S}$}                                                                        \\
    \bottomrule
    \multicolumn{10}{@{}p{5.5in}@{}}{\scriptsize $^{\dagger}$a dash means no cap.\quad
    $^{\ddagger}$50 on banking; 200 steps overall.\quad
    $^{\P}$and a wall-time limit of 3\,h (30B), 4\,h (27B) or 2\,h (8B).\quad
    $^{\S}$truncated to $M{-}W{-}1$ tokens.}
  \end{tabular}
\end{table}

\noindent\textbf{Agent loop.}
All three harnesses keep the history raw: every generated token, reasoning included, stays in the context for the rest of the session and is never stripped or re-rendered, so its KV entries leave only when the eviction method evicts them. For Muse-Glimmer-30B and Qwen3.8-27B the harnesses bound the loop at the tool-call caps of Table~\ref{tab:protocol}: a further call is refused and the harness appends a directive to answer, which the model does without tools. The cap is checked once per generation, so a generation that chains several calls can overshoot it, and a document or tool result already returned in the session is replaced by a short stub. Qwen3-8B runs without these limits, which it does not need: with the full KV cache it makes a median of 1 search per BrowseComp-Plus query, and only 4 of its 200 queries and 1 of its 325 $\tau^2$-bench tasks would have reached a cap. Each query, trial or instance gets its own seed, derived from the run's seed 42.

\noindent\textbf{Implementation details.}
In HuggingFace Transformers, MEMENTO runs Algorithms~\ref{alg:memento-prefill}, \ref{alg:memento-decode} and~\ref{alg:memento-turn} with variable-length FlashAttention kernels, which give the real and the re-fed token of a decoding step different masks within their shared forward. The first prompt fits one prefill chunk on BrowseComp-Plus and takes 2 to 8 chunks on $\tau^2$-bench and 1 to 5 on SWE-bench Verified.

\subsection{Baselines in the Streaming Regime}
\label{app:qdep}

Every baseline keeps its published score and settings and evicts at MEMENTO's eviction instants: after the prompt, every $B=128$ decoded tokens and at every turn boundary. H2O alone keeps its own clock.

\noindent\textbf{Query-agnostic baselines.}
KeyDiff, Expected Attention and LagKV are implemented in kvpress \citep{devoto2025expected} as prefill-time compressors that prune the prompt once, to a compression ratio. We port their scoring functions and, at every eviction instant, re-score every entry a head holds and keep the top $M$, with a recency window of 256. Expected Attention looks 512 positions ahead with the covariance and value-norm terms, and LagKV scores with a lag of 1,024 and always keeps its first 16 entries and its last lag partition together with the incomplete one after it. StreamingLLM keeps the most recent entries after the protected ones.

\noindent\textbf{Baselines that score by the writer's attention.}
SnapKV, RocketKV and H2O score an entry by the writer's attention (Section~\ref{sec:method}): the queries that tokens computed when they were written, reused at eviction time, with nothing reread. They run on MEMENTO's cache under its budget accounting: entries are stored once per KV head, and entries that MEMENTO would not yet have scored are exempt from eviction. Table~\ref{tab:qdep-setup} lists their settings, and their rows in Tables~\ref{tab:bcp}, \ref{tab:bcp-full} and~\ref{tab:tau-full} come from these runs. On Qwen3-8B they run on $\tau^2$-bench only.

\begin{table}[t]
  \centering
  \footnotesize
  \caption{\textbf{Methods that score by the writer's attention}, against MEMENTO. All four share MEMENTO's budget, $M=4096$ per head on average under one global threshold across layers and heads, and its protected prefix $P_{\mathrm{prot}}$ (Table~\ref{tab:protocol}). Every $B$: MEMENTO's eviction instants.}
  \label{tab:qdep-setup}
  \begin{tabular}{@{}lllll@{}}
    \toprule
             & Score from                       & Exempt by recency & Eviction           & Setting                       \\
    \midrule
    MEMENTO  & the rereads (recall score)       & newest $W=256$    & every $B$          & --                            \\
    SnapKV   & newest 32 queries, kernel 7      & newest 256        & every $B$          & LongBench, its paper          \\
    RocketKV & newest 128 queries, kernel 63    & newest 256        & every $B$          & multi-turn SCBench, its paper \\
    H2O      & all earlier queries, accumulated & newest 2,048      & every forward pass & its paper                     \\
    \bottomrule
  \end{tabular}
\end{table}

\noindent\textbf{SnapKV.}
The release compresses each prompt once, at prefill, with the attention of its last 32 tokens, stores the selection per query head and appends the generated tokens, so the cache grows past the budget until the next prompt. Here the vote is recomputed at every eviction instant. The newest 32 queries attend over every entry the head holds. Their softmax weights are summed over the 32 queries and over the query heads of the KV group and max-pooled with a kernel of 7, and the result is the entry's score. The 32 entries of the observation window lie inside the recency window and are kept whole, as in the original.

\noindent\textbf{RocketKV.}
The release selects in two stages. The first is SnapKV's vote with a window of 128 queries and a kernel of 63, scored per KV head once per turn, with a fixed share of the budget for every head. The second runs at every decoding step and estimates attention from a few query dimensions and page summaries to decide which entries the step reads. The multi-turn variant keeps every entry and uses the first stage only to narrow what the second reads. Here the first stage evicts, at MEMENTO's instants. The second, with every stored entry read as in our runs, changes nothing about what survives, so the RocketKV and SnapKV rows differ only in the window and the kernel.

\noindent\textbf{H2O.}
The release evicts after every forward pass and gives half of the budget to the most recent entries. Both are kept here. Every query of every forward pass attends over every entry its head holds. The softmax weights are summed over the queries and over the query heads of the KV group and added to a running score that follows the entry through evictions, H2O's accumulated attention mass. The newest 2,048 entries of every head stand in for the recent half of the budget and are never eviction candidates, and the cache is cut back to the budget after every forward pass instead of every $B$ tokens. This cut is why H2O's KV/head in Tables~\ref{tab:bcp-full} and~\ref{tab:tau-full} is exactly $M$ while every other eviction row sits slightly above it.

\subsection{Full BrowseComp-Plus Results}
\label{app:bcp-full}

Table~\ref{tab:bcp-full} extends Table~\ref{tab:bcp} with Qwen3-8B.

\begin{table}[t]
  \centering
  \footnotesize
  \setlength{\tabcolsep}{5pt}
  \renewcommand{\arraystretch}{0.87}
  \caption{BrowseComp-Plus, 200 queries, $M=4096$. CI: 95\% Wald half-width (pp). Format: share of answers with the required \texttt{Exact Answer:} field. Searches: mean search calls per query; Appendix~\ref{app:exp-setup} gives the cap and how a query can exceed it. KV/head: mean over queries. Bold: best eviction method.}
  \label{tab:bcp-full}
  \begin{tabular}{@{}lcccccr@{}}
    \toprule
    Method             & Acc.\ (\%)    & Correct          & CI (pp) & Format (\%)   & Searches & KV/head \\
    \midrule
    \multicolumn{7}{@{}l}{\textbf{Muse-Glimmer-30B}}                                                     \\
    full KV cache      & 55.0          & 110/200          & 6.9     & 82.5          & 23.07    & 35,450  \\
    StreamingLLM       & 5.0           & 10/200           & 3.0     & 90.0          & 28.43    & 4,162   \\
    KeyDiff            & 11.5          & 23/200           & 4.4     & 25.0          & 24.77    & 4,168   \\
    Expected Attention & 37.5          & 75/200           & 6.7     & 49.0          & 24.49    & 4,163   \\
    LagKV              & 9.0           & 18/200           & 4.0     & 84.0          & 24.78    & 4,160   \\
    H2O                & 32.5          & 65/200           & 6.5     & 55.0          & 24.54    & 4,096   \\
    SnapKV             & 32.0          & 64/200           & 6.5     & 61.5          & 24.43    & 4,164   \\
    RocketKV           & 20.5          & 41/200           & 5.6     & 38.5          & 24.51    & 4,166   \\
    MEMENTO            & \textbf{51.0} & \textbf{102/200} & 6.9     & \textbf{93.5} & 23.84    & 4,157   \\
    \midrule
    \multicolumn{7}{@{}l}{\textbf{Qwen3.8-27B}}                                                          \\
    full KV cache      & 58.0          & 116/200          & 6.8     & 100.0         & 15.97    & 47,196  \\
    StreamingLLM       & 19.5          & 39/200           & 5.5     & 69.5          & 19.53    & 4,161   \\
    KeyDiff            & 8.0           & 16/200           & 3.8     & 79.5          & 19.46    & 4,166   \\
    Expected Attention & 38.0          & 76/200           & 6.7     & 86.5          & 17.30    & 4,155   \\
    LagKV              & 28.5          & 57/200           & 6.3     & \textbf{99.0} & 18.54    & 4,163   \\
    H2O                & 38.5          & 77/200           & 6.7     & 71.5          & 17.16    & 4,096   \\
    SnapKV             & 36.5          & 73/200           & 6.7     & 77.5          & 16.75    & 4,162   \\
    RocketKV           & 35.5          & 71/200           & 6.6     & 80.5          & 17.62    & 4,161   \\
    MEMENTO            & \textbf{48.5} & \textbf{97/200}  & 6.9     & 97.5          & 16.61    & 4,159   \\
    \midrule
    \multicolumn{7}{@{}l}{\textbf{Qwen3-8B}}                                                             \\
    full KV cache      & 14.0          & 28/200           & 4.8     & 91.5          & 2.72     & 13,734  \\
    StreamingLLM       & 9.5           & 19/200           & 4.1     & 9.5           & 0.86     & 4,079   \\
    KeyDiff            & 7.5           & 15/200           & 3.7     & \textbf{91.5} & 1.80     & 4,088   \\
    Expected Attention & \textbf{12.5} & \textbf{25/200}  & 4.6     & 73.0          & 1.75     & 4,106   \\
    LagKV              & 11.0          & 22/200           & 4.3     & 70.0          & 1.75     & 4,079   \\
    MEMENTO            & 11.5          & 23/200           & 4.4     & 70.5          & 3.18     & 4,139   \\
    \bottomrule
  \end{tabular}
\end{table}

\textbf{With MEMENTO the agent searches and answers much as it does with the full KV cache.} Its answers follow the required format on 93.5\% of Muse-Glimmer-30B queries, more than with any baseline, and on 97.5\% of Qwen3.8-27B queries, against 71.5\% for H2O, the most accurate baseline. It also exhausts its 25 searches less often than with any baseline: on 88.0\% of Muse-Glimmer-30B queries, against 96.0\% to 98.5\% for the baselines and 81.5\% for the full cache, and on 39.0\% of Qwen3.8-27B queries, against 46.5\% to 66.5\% and 34.0\%.

\subsection{Full \texorpdfstring{$\tau^2$}{tau2}-bench Results}
\label{app:tau-full}

Table~\ref{tab:tau-full} extends Table~\ref{tab:tau} with Qwen3-8B.

\begin{table}[t]
  \centering
  \footnotesize
  \setlength{\tabcolsep}{3.5pt}
  \renewcommand{\arraystretch}{0.87}
  \caption{$\tau^2$-bench pass$^1$ (\%) at $M=4096$. KV/head is 4,163 to 4,261 under eviction, exactly 4,096 for H2O (Appendix~\ref{app:qdep}), and 8.3k to 17.1k with the full KV cache. Bold: best eviction method per column.}
  \label{tab:tau-full}
  \begin{tabular}{l ccc ccc ccc}
    \toprule
                       & \multicolumn{3}{c}{Muse-Glimmer-30B} & \multicolumn{3}{c}{Qwen3.8-27B} & \multicolumn{3}{c}{Qwen3-8B}                                                                                                \\
    \cmidrule(lr){2-4} \cmidrule(lr){5-7} \cmidrule(lr){8-10}
    Method             & retail                               & telecom                         & banking                      & retail        & telecom       & banking       & retail        & telecom       & banking      \\
    \midrule
    full KV cache      & 83.3                                 & 92.1                            & 43.3                         & 86.0          & 93.0          & 42.3          & 41.2          & 18.4          & 5.2          \\
    \midrule
    StreamingLLM       & 36.8                                 & 23.7                            & 5.2                          & 7.0           & 14.9          & 7.2           & 13.2          & 15.8          & \textbf{6.2} \\
    KeyDiff            & 49.1                                 & 50.0                            & 11.3                         & 20.2          & 33.3          & 11.3          & 5.3           & 12.3          & 5.2          \\
    Expected Attention & 21.9                                 & 22.8                            & 9.3                          & 6.1           & 34.2          & 13.4          & 17.5          & \textbf{23.7} & 4.1          \\
    LagKV              & 47.4                                 & 33.3                            & 9.3                          & 21.9          & 17.5          & 12.4          & 19.3          & 13.2          & 5.2          \\
    \midrule
    H2O                & 57.0                                 & 55.3                            & 17.5                         & 26.3          & 61.4          & 12.4          & \textbf{35.1} & 14.9          & 4.1          \\
    SnapKV             & 30.7                                 & 17.5                            & 8.2                          & 21.1          & 13.2          & 9.3           & 19.3          & 9.6           & 4.1          \\
    RocketKV           & 35.1                                 & 16.7                            & 11.3                         & 25.4          & 18.4          & 12.4          & 16.7          & 13.2          & \textbf{6.2} \\

    \midrule
    MEMENTO            & \textbf{83.3}                        & \textbf{75.4}                   & \textbf{18.6}                & \textbf{64.0} & \textbf{76.3} & \textbf{20.6} & 34.2          & 16.7          & 3.1          \\
    \bottomrule
  \end{tabular}
\end{table}

\subsection{Full SWE-bench Verified Results}
\label{app:swe-full}

Table~\ref{tab:swe-full} extends Table~\ref{tab:swe} with Qwen3.8-27B, Qwen3-8B and the sessions that end after three consecutive malformed replies.

\begin{table}[t]
  \centering
  \footnotesize
  \setlength{\tabcolsep}{5pt}
  \renewcommand{\arraystretch}{0.87}
  \caption{SWE-bench Verified, 200 instances, $M=8192$; columns as in Table~\ref{tab:swe}. Bold: best eviction method (fewest for the limits, malformed replies and steps); Qwen3-8B's three methods are within four instances of each other, so none is bold. Qwen3.8-27B was not run with Expected Attention; its eviction baseline is FastKVzip (Appendix~\ref{app:fastkvzip}).
  }
  \label{tab:swe-full}
  \begin{tabular}{@{}lccccccc@{}}
    \toprule
                       & \multicolumn{2}{c}{Resolved} & \multicolumn{4}{c}{Termination (sessions)} &                                                                     \\
    \cmidrule(lr){2-3} \cmidrule(lr){4-7}
    Method             & \#                           & \%                                         & Submitted    & Ctx.\ limit & Step limit  & Malformed  & Steps       \\
    \midrule
    \multicolumn{8}{@{}l}{\textbf{Muse-Glimmer-30B}}                                                                                                                     \\
    full KV cache      & 147                          & 73.5                                       & 199          & 0           & 1           & 0          & 74          \\
    Expected Attention & 130                          & 65.0                                       & 164          & 10          & 26          & \textbf{0} & 87          \\
    MEMENTO            & \textbf{143}                 & \textbf{71.5}                              & \textbf{189} & \textbf{1}  & \textbf{10} & \textbf{0} & \textbf{74} \\
    \midrule
    \multicolumn{8}{@{}l}{\textbf{Qwen3.8-27B}}                                                                                                                          \\
    full KV cache      & 167                          & 83.5                                       & 195          & 5           & 0           & 0          & 42          \\
    FastKVzip          & 50                           & 25.0                                       & 53           & 147         & \textbf{0}  & \textbf{0} & 95          \\
    MEMENTO            & \textbf{154}                 & \textbf{77.0}                              & \textbf{174} & \textbf{26} & \textbf{0}  & \textbf{0} & \textbf{43} \\
    \midrule
    \multicolumn{8}{@{}l}{\textbf{Qwen3-8B}}                                                                                                                             \\
    full KV cache      & 6                            & 3.0                                        & 132          & 11          & 28          & 29         & 21          \\
    Expected Attention & 7                            & 3.5                                        & 144          & 7           & 33          & 16         & 20.5        \\
    MEMENTO            & 3                            & 1.5                                        & 147          & 7           & 5           & 41         & 16          \\
    \bottomrule
  \end{tabular}
\end{table}

Qwen3-8B resolves 6 of the 200 instances even with the full KV cache and leaves 128 of its 200 patches empty, so its three rows are within noise of each other.

\subsection{Trained Scorers: FastKVzip and DBTrimKV}
\label{app:fastkvzip}

FastKVzip and DBTrimKV score entries with a trained gate, and so are not training-free like the methods of Section~\ref{sec:experiment}. A gate scores an entry once, when the entry is created, with weights trained to predict which entries later attention will need. Both evict in MEMENTO's streaming regime, at the same budget and with the same protected prefix, and for DBTrimKV we also vary the gate's training data. \textbf{A gate comes close to MEMENTO only when it is trained on rollouts of the task itself, while MEMENTO needs no training data.}

\noindent\textbf{FastKVzip.}
FastKVzip \citep{kim2026fastkvzip}, the successor of KVzip \citep{kim2025kvzip}, scores each entry with a trained gate. The gate predicts the attention that KVzip's reconstruction pass would give the entry, so no reconstruction pass runs at inference. FastKVzip keeps its own recency window of 128 entries and, like MEMENTO, spends $M$ entries per KV head on average under one global threshold across layers and heads. Muse-Glimmer-30B and Qwen3.8-27B have no public gate. We train gates for them with its recipe, on about 1M tokens of FineWeb-Edu web text. Table~\ref{tab:fastkvzip} gives the results.

\begin{table}[t]
  \centering
  \footnotesize
  \setlength{\tabcolsep}{5pt}
  \renewcommand{\arraystretch}{0.87}
  \caption{\textbf{FastKVzip against MEMENTO}: BrowseComp-Plus accuracy and SWE-bench Verified resolved rate (\%). The full-KV and MEMENTO columns are the runs of Tables~\ref{tab:bcp} and~\ref{tab:swe-full}; FastKVzip runs at the same settings. Bold: best eviction method per row.}
  \label{tab:fastkvzip}
  \begin{tabular}{@{}llccc@{}}
    \toprule
    Benchmark                           & Model            & Full KV & FastKVzip & MEMENTO       \\
    \midrule
    \multirow{2}{*}{BrowseComp-Plus}    & Muse-Glimmer-30B & 55.0    & 7.0       & \textbf{51.0} \\
                                        & Qwen3.8-27B      & 58.0    & 16.5      & \textbf{48.5} \\
    \midrule
    \multirow{2}{*}{SWE-bench Verified} & Muse-Glimmer-30B & 73.5    & 31.5      & \textbf{71.5} \\
                                        & Qwen3.8-27B      & 83.5    & 25.0      & \textbf{77.0} \\
    \bottomrule
  \end{tabular}
\end{table}

FastKVzip falls far behind MEMENTO on both benchmarks (Table~\ref{tab:fastkvzip}). On BrowseComp-Plus it answers 14 and 33 of the 200 queries on Muse-Glimmer-30B and Qwen3.8-27B, below Expected Attention, and only 15.0\% and 20.0\% of its answers follow the required format. On SWE-bench Verified with Muse-Glimmer-30B it resolves 63 instances, against 143 for MEMENTO, which resolves 83 that FastKVzip misses while FastKVzip resolves 3 that MEMENTO misses. The patches it submits mostly resolve, 63 of 70, but 118 of its 200 sessions end at the step or context limit, and its median session takes 193.5 calls, against 74 for MEMENTO. On Qwen3.8-27B it resolves 50 instances, against 154, and none that MEMENTO misses, while 147 of its sessions reach the context limit. The gate scores each entry once, yet on these benchmarks which entries matter changes as later content arrives; MEMENTO's rereads re-measure each entry as that content arrives.

\noindent\textbf{DBTrimKV.}
DBTrimKV \citep{bui2026dbtrimkv} learns a retention gate for each head. The gate scores every entry when it is created, and the lowest-scoring entries are evicted under one budget shared across layers and heads. No gates exist for our models, so we train them with the authors' recipe: their gate architecture and loss (next-token prediction, KL to the full-cache model and a capacity term set to our test budget), AdamW with cosine decay and the base model frozen, on B200 GPUs. Only the training data vary. In-domain gates train on full-cache rollouts of the same model and agent loop, on BrowseComp-Plus questions disjoint from the 200 test questions. They train for 20 epochs so that the gates converge, with 100 and 400 rollouts as data-scale controls. Out-of-domain gates train on OpenR1-Math-220k, the corpus of the released gates. One uses a subset packed to the lengths and token count of the 200 in-domain rollouts. The other uses the whole corpus at the authors' scale, one epoch over 524M tokens.

DBTrimKV's released rule cuts the cache back to the budget after every forward pass and shields only the protected prefix. For a comparison in which only the score differs, the gates run at test time under MEMENTO's schedule: the eviction instants of Algorithms~\ref{alg:memento-decode} and~\ref{alg:memento-turn}, the $W=256$ recency window, and the exemption of entries MEMENTO would not yet have scored, as for SnapKV, RocketKV and H2O (Appendix~\ref{app:qdep}).

\begin{table}[t]
  \centering
  \footnotesize
  \setlength{\tabcolsep}{4pt}
  \renewcommand{\arraystretch}{0.9}
  \caption{\textbf{DBTrimKV against MEMENTO}, Muse-Glimmer-30B on BrowseComp-Plus (200 test questions, accuracy \%), under MEMENTO's budget and eviction schedule, so that only the score differs. Bold: best eviction method.}
  \label{tab:dbtrimkv}
  \begin{tabular}{@{}llrrc@{}}
    \toprule
    Training data                      & Rollouts & Tokens & Epochs & Accuracy      \\
    \midrule
    In-domain rollouts                 & 200      & 7.37M  & 20     & 43.0          \\
    In-domain rollouts                 & 100      & --     & 20     & 47.0          \\
    In-domain rollouts                 & 400      & --     & 10     & 43.0          \\
    In-domain rollouts                 & 400      & --     & 20     & 40.0          \\
    OpenR1-Math, length-matched subset & --       & 7.37M  & 20     & 9.5           \\
    OpenR1-Math, whole corpus          & --       & 524M   & 1      & 9.0           \\
    \midrule
    MEMENTO (training-free)            & --       & --     & --     & \textbf{51.0} \\
    Full KV cache                      & --       & --     & --     & 55.0          \\
    \bottomrule
  \end{tabular}
\end{table}

Gates trained on the agent's own rollouts come closest to MEMENTO, 43.0\% with 200 rollouts and 47.0\% with 100, against 51.0\% (Table~\ref{tab:dbtrimkv}). Gates trained on math traces reach 9.5\% with a subset of the same size and 9.0\% with the whole 524M-token corpus, the scale of the released gates, close to FastKVzip's web-text gate, and fewer than half of their answers follow the required format. \textbf{Seventy times more math data changes nothing, so what decides a gate is its training distribution:} a gate trained on reasoning traces learns which entries a solver attends to, and a search agent attends to different ones.

Nor does more in-domain data help at the scale a benchmark affords. Under the same recipe, 100, 200 and 400 rollouts reach 47.0\%, 43.0\% and 40.0\%; at an equal number of updates, 200 and 400 rollouts answer exactly the same number of questions, and the training KL converges to the same plateau at every size. Much more in-domain data would need full-cache rollouts beyond the 630 non-test questions of the benchmark, that is, running the agent without eviction on more tasks than one evaluates.

\noindent\textbf{Trade-off between learned and training-free eviction.}
A learned gate scores an entry with one small forward pass and so costs almost nothing at inference, and with training data from the task it comes within 4 points of MEMENTO. Its costs come before deployment, and again for every new model and task. Its training data must match the task, since FastKVzip's web-text gate and DBTrimKV's math gates reach 7.0\% to 9.5\% on BrowseComp-Plus with Muse-Glimmer-30B, and in-domain gates need full-cache rollouts of the target agent, which cost as much as running the agent without eviction and, at the scales of Table~\ref{tab:dbtrimkv}, do not improve when the rollouts double. MEMENTO needs no training and no task data: the same procedure runs unchanged on all three models and benchmarks, because it measures within each session which entries the session's later content recalls, and the rereads this takes ride on decoding at little cost (Section~\ref{sec:exp-speed}).

\subsection{Speed and Memory}
\label{app:speed}

\noindent\textbf{Setup.} The measurements behind Section~\ref{sec:exp-speed} compare MEMENTO with full attention in the same vLLM engine. The 28,555 generated tokens of a request are the length of the longest reference generation on the AIME24 math problems. Peak HBM is the NVML peak of the whole process tree, so it includes every allocation of our implementation.

\noindent\textbf{vLLM implementation.} vLLM's paged cache assumes that all layers and heads of a request hold the same positions, whereas under MEMENTO each KV head keeps its own. Every request therefore owns one fixed-capacity block sized for the bound ($M$ plus room for the recency window, the chunk being written and the copies being reread; 0.63~GiB per request for Qwen3-8B), inside which each layer and KV head has its own length and page table. At each commit the scores and the single global threshold are computed on the GPU, a compaction kernel moves each head's surviving rows to the front, and pages move between the heads of a request but never across requests, so no step copies the cache to the host. Decoding uses vLLM's variable-length FlashAttention-3 kernel unmodified, with each (request, KV head) passed as one sequence of its own length.

The copies of a reread live in request-private pages outside every page table that decoding and eviction use, and the next chunk reuses them. Because rows are stored in order, the reread's mask reduces to lengths: the real token reads every retained row, and the re-fed token reads the rows present when its chunk completed, followed by the copies before it, either through a FlashAttention-3 kernel extended with this paired mask or through two calls to the stock kernel merged by their log-sum-exps. FlashAttention returns no attention weights, so each re-fed token's query and log-sum-exp are stored and one kernel recomputes a chunk's credits when its reread completes. Each combined forward is captured as a CUDA graph per batch size.

\noindent\textbf{Throughput under a memory budget.} With vLLM's default CUDA-graph sizes, which pad a batch of six to eight, MEMENTO decodes at $3.17\times$ the total throughput of full attention in the 24~GiB setting of Section~\ref{sec:exp-speed} (Table~\ref{tab:budget24}); the $4.2\times$ there comes from graphs captured at the exact batch size (Table~\ref{tab:speed-attrib}). \textbf{At a matched batch of four, where both fit, MEMENTO uses 58\% of full attention's peak memory and still decodes each request $1.02\times$ as fast} over the whole generation, and $1.18\times$ as fast per step beyond 16k tokens: full attention reads every cached entry at every step, while MEMENTO's cost per step, rereads included, is bounded by the budget.

\begin{table}[t]
  \centering
  \footnotesize
  \setlength{\tabcolsep}{5pt}
  \renewcommand{\arraystretch}{0.9}
  \caption{\textbf{Decoding under a memory budget.} Qwen3-8B, one H200, single-turn requests of 28,705 tokens (a 150-token prompt and 28,555 generated tokens), vLLM's default CUDA-graph sizes. The 24~GiB budget caps the whole process, weights included. vs.\ full compares total throughput in the first block and per-request speed in the other two; the single request is compared with the full-attention request of the first block.}
  \label{tab:budget24}
  \begin{tabular}{@{}llccccc@{}}
    \toprule
    Setting                        & Method         & Requests & Total tok/s & Per-request tok/s & vs.\ full    & Peak HBM \\
    \midrule
    \multirow{2}{*}{24~GiB budget} & Full attention & 1        & 181.5       & 181.5             & $1.00\times$ & 23.0~GiB \\
                                   & MEMENTO        & 6        & 574.5       & 96.2              & $3.17\times$ & 23.8~GiB \\
    \midrule
    \multirow{2}{*}{Matched batch} & Full attention & 4        & 562.8       & 140.7             & $1.00\times$ & 38.2~GiB \\
                                   & MEMENTO        & 4        & 576.4       & 144.1             & $1.02\times$ & 22.2~GiB \\
    \midrule
    Single request, 24~GiB         & MEMENTO        & 1        & 167.6       & 167.6             & $0.92\times$ & --       \\
    \bottomrule
  \end{tabular}
\end{table}


\noindent\textbf{What the rereads cost.} \textbf{Rereading inside the decode forward keeps every step short, however the requests arrive} (Table~\ref{tab:speed-attrib}). With aligned arrivals its p99 step is 13.4~ms, against 90.1~ms when a whole chunk is reread in one forward at its end; with staggered arrivals its stall time is 0.9~s, against 114~s for the whole-chunk schedule, up from 42~s aligned. Its throughput is the same either way, 746.9 tokens/s aligned and 749.7 staggered.

\begin{table}[t]
  \centering
  \footnotesize
  \setlength{\tabcolsep}{4pt}
  \renewcommand{\arraystretch}{0.9}
  \caption{\textbf{Where the throughput comes from.} Qwen3-8B, one H200, 24~GiB budget, six concurrent single-turn requests of 28,705 tokens, CUDA graphs captured at the exact batch size. The three MEMENTO rows run the same rereads and differ only in when they run (Section~\ref{sec:exp-speed}). Aligned: all six requests start together. Staggered: request $i$ starts $21i$ decode steps late, so the chunk boundaries of different requests do not coincide. A stall is a step at least $3\times$ the median step; stall time is its excess over the median. n/a: the full cache fits one request at this budget, and the second-forward schedule costs the same at every step, so staggering does not change it.}
  \label{tab:speed-attrib}
  \scriptsize
  \setlength{\tabcolsep}{3pt}
  \begin{tabular}{@{}lcccccc@{}}
    \toprule
    Method                                                             & \makecell{Aligned                                                                \\tok/s} & \makecell{Staggered\\tok/s} & \makecell{vs.\ full\\(aligned)} & \makecell{Step p50 / p99\\aligned (ms)} & \makecell{Stall time\\aligned / staggered} & \makecell{Peak\\HBM} \\
    \midrule
    Full KV cache (fits 1 request)                                     & 178.3             & n/a   & $1.00\times$ & 5.6 / 6.1   & 0.02~s       & 23.0~GiB \\
    StreamingLLM (same budget, no scoring)                             & 857.1             & 855.0 & $4.81\times$ & 6.6 / 25.4  & 13~s / 18~s  & 23.3~GiB \\
    MEMENTO, second forward at every step                              & 449.4             & n/a   & $2.52\times$ & 13.0 / 14.7 & 15~s / n/a   & 23.8~GiB \\
    MEMENTO, whole chunk in one forward at its end                     & 763.3             & 585.4 & $4.28\times$ & 6.5 / 90.1  & 42~s / 114~s & 23.6~GiB \\
    MEMENTO, inside the decode forward (Alg.~\ref{alg:memento-decode}) & 746.9             & 749.7 & $4.19\times$ & 7.7 / 13.4  & 12~s / 0.9~s & 23.9~GiB \\
    \bottomrule
  \end{tabular}
\end{table}

\noindent\textbf{Offloading instead of evicting.} MEMENTO discards an evicted entry and never reloads it, so it moves no data between the GPU and host memory. Table~\ref{tab:offload} tests what keeping evicted KV in host memory would change, in the setup of Table~\ref{tab:speed-attrib}: \textbf{the copies are cheap, but they do not raise throughput.}

The rows one commit evicts, 18~MiB per request, move to host memory in 0.41~ms and back in 0.39~ms, so offloading every evicted row would add about 0.25\% to the decoding time and a host buffer of 3.3~GiB per request. A step, however, attends only to KV on the GPU, so the entries a request brings back need room there, and fewer requests fit. At the far end, vLLM serves the full cache under the same 24~GiB limit by moving preempted requests' KV to host memory, at 378.3 tokens/s, or by recomputing it, at 390.0 tokens/s, about half of MEMENTO's 746.9 tokens/s.


\begin{table}[t]
  \centering
  \footnotesize
  \setlength{\tabcolsep}{5pt}
  \renewcommand{\arraystretch}{0.9}
  \caption{\textbf{Evicted KV in host memory.} Qwen3-8B, one H200, pinned host memory. Top: transfers for one 28,705-token request, timed in isolation. Bottom: six such requests under a 24~GiB limit; vLLM's native CPU offloading uses a 30~GiB host buffer. For the full cache, Peak HBM exceeds the 24~GiB limit, which vLLM applies to its own memory pool.}
  \label{tab:offload}
  \begin{tabular}{@{}llrr@{}}
    \toprule
    \multicolumn{2}{@{}l}{Transfer (one request)}                                & Size     & Time     \\
    \midrule
    \multicolumn{2}{@{}l}{Offload the rows evicted at one commit (gather)}       & 18~MiB   & 0.41~ms  \\
    \multicolumn{2}{@{}l}{Bring 128 rows per head back (scatter)}                & 18~MiB   & 0.39~ms  \\
    \multicolumn{2}{@{}l}{Everything a request has evicted, one contiguous copy} & 3.3~GiB  & 65~ms    \\
    \midrule
    \multicolumn{2}{@{}l}{Six requests, 24~GiB limit}                            & Tokens/s & Peak HBM \\
    \midrule
    \multicolumn{2}{@{}l}{Full KV cache, native CPU offloading}                  & 378.3    & 25.5~GiB \\
    \multicolumn{2}{@{}l}{Full KV cache, preempt-and-recompute}                  & 390.0    & 25.1~GiB \\
    \multicolumn{2}{@{}l}{MEMENTO (interleaved), evicted and never reloaded}     & 746.9    & 23.9~GiB \\
    \bottomrule
  \end{tabular}
\end{table}

\subsection{Horizon and Divergence Analyses of the Evidence Tables}
\label{app:evidence-horizon}

This subsection extends the tables of Section~\ref{sec:evidence} to later turns and to turns that change direction, on the same BrowseComp-Plus data, the 1,309 turn boundaries of 64 full-cache sessions. SnapKV uses its released observation window, the last 32 queries before the boundary, max-pooled with kernel 7. Past attention (H2O) is the attention accumulated from all earlier queries.

\noindent\textbf{Beyond the next turn.} Table~\ref{tab:ev-horizon} compares the single selection at the boundary with more of the future; for the whole remaining trajectory, $\mathrm{Oracle}_h$ adds up all later turns. Apart from the request oracles, MEMENTO keeps the most at every horizon, and \textbf{its lead over SnapKV grows with the horizon}, from 2.0 points for the next turn to 6.6 points for the whole trajectory, also when every horizon is measured on the same boundaries. A single request says less and less about the turns after it: the request oracle's overlap falls from 88.5\% for the next turn to 71.1\% over the whole trajectory, while MEMENTO's rises from 56.1\% to 60.6\%.

\begin{table}[t]
  \centering
  \footnotesize
  \setlength{\tabcolsep}{5pt}
  \renewcommand{\arraystretch}{0.9}
  \caption{\textbf{Overlap beyond the next turn} (\%) with $\mathrm{Oracle}_h$, which keeps the $M$ KV the next $h$ turns attend to most; each column uses the boundaries with at least $h$ turns left (1,309 / 1,245 / 1,117 / 869 / 1,309). $^\dagger$References that see the next request(s): the request oracle of Table~\ref{tab:ev-relational} sees one, request oracle$_h$ the next $h$.}
  \label{tab:ev-horizon}
  \begin{tabular}{@{}lccccc@{}}
    \toprule
    Eviction rule                                  & Next turn     & Next 2        & Next 4        & Next 8        & Whole trajectory \\
    \midrule
    Random                                         & 29.0          & 30.0          & 31.4          & 34.7          & 29.1             \\
    Key norm                                       & 29.4          & 30.4          & 31.8          & 35.0          & 29.4             \\
    Value norm                                     & 30.8          & 32.4          & 34.1          & 37.6          & 31.6             \\
    Key distinctiveness (KeyDiff)                  & 21.5          & 21.7          & 22.6          & 25.7          & 20.1             \\
    Past attention (H2O)                           & 51.2          & 53.8          & 56.3          & 59.6          & 55.6             \\
    SnapKV (last 32 queries)                       & 54.1          & 53.6          & 54.4          & 57.2          & 54.0             \\
    MEMENTO                                        & \textbf{56.1} & \textbf{58.6} & \textbf{61.0} & \textbf{63.6} & \textbf{60.6}    \\
    \midrule
    Request oracle$^\dagger$ (next request)        & 88.5          & 78.5          & 75.3          & 75.4          & 71.1             \\
    Request oracle$_h^\dagger$ (next $h$ requests) & 88.5          & 88.6          & 88.8          & 89.5          & 82.9             \\
    \bottomrule
  \end{tabular}
\end{table}

\noindent\textbf{When the next turn changes direction.} Table~\ref{tab:ev-shift} splits the boundaries into tertiles by how far the next turn's attention moves from the current turn's, $1-\mathrm{overlap}(\text{top-}M_{t+1},\text{top-}M_t)$. Every rule that sees only the past loses overlap as the shift grows, and so does random selection, because the oracle set itself moves. MEMENTO remains the best such rule in every tertile, ahead of SnapKV by 1.3, 4.3 and 0.7 points from the low- to the high-shift tertile.

\begin{table}[t]
  \centering
  \footnotesize
  \setlength{\tabcolsep}{5pt}
  \renewcommand{\arraystretch}{0.9}
  \caption{\textbf{Next-turn overlap by how far the next turn diverges} (\%): the overlap of Table~\ref{tab:ev-relational} split at the tertiles of the shift between consecutive turns (437 / 436 / 436 boundaries, mean shift 0.20 / 0.37 / 0.52). Compare within a column.}
  \label{tab:ev-shift}
  \begin{tabular}{@{}lccc@{}}
    \toprule
    Eviction rule                           & Low shift     & Mid shift     & High shift    \\
    \midrule
    Random                                  & 41.7          & 23.0          & 17.1          \\
    Key norm                                & 42.0          & 23.5          & 17.7          \\
    Value norm                              & 42.8          & 25.6          & 19.3          \\
    Key distinctiveness (KeyDiff)           & 33.4          & 14.7          & 12.1          \\
    Past attention (H2O)                    & 59.6          & 48.2          & 42.1          \\
    SnapKV (last 32 queries)                & 63.5          & 49.0          & 45.4          \\
    MEMENTO                                 & \textbf{64.8} & \textbf{53.3} & \textbf{46.1} \\
    \midrule
    Request oracle$^\dagger$ (next request) & 91.7          & 88.3          & 84.1          \\
    \bottomrule
  \end{tabular}
\end{table}

\noindent\textbf{Repeated selection after a change of direction.} Table~\ref{tab:ev-shift-kept} follows the selection at each boundary for eight more turns. \textbf{Eight turns later MEMENTO keeps more than SnapKV in every tertile, with the largest lead where the direction changes most}, 9.5 points, and in the high-shift tertile it keeps more at every $k$. A large shift means that the next turn attends to entries the previous turn's queries did not favor. After such a change, each chunk the agent writes is reread and its credits go to the older entries the new direction needs, which a latest-window score has already let go.

The kept rate is measured as in Table~\ref{tab:ev-holes}. At a boundary $t$, each rule keeps $M$ entries per KV head from the evictable cache, which holds every entry except the protected prefix and the $W$ newest. At each later boundary it selects again, as eviction does: it ranks the entries it still holds and those that have just left the recency window by its own score and keeps the top $M$. At turn $t+k$, for each decoding token and query head, we take the entry the query attends to most in the full cache; the query counts if that entry was in the evictable cache at $t$, and the entry is kept if the rule still holds it when turn $t+k$ begins. The kept rate is the share of counted queries whose entry is kept, pooled within a session and averaged over sessions. Each boundary goes into the tertile of its shift, and a tertile's value is the mean over the sessions with a boundary in it.

\begin{table}[t]
  \centering
  \footnotesize
  \setlength{\tabcolsep}{5pt}
  \renewcommand{\arraystretch}{0.9}
  \caption{\textbf{Kept rate $k$ turns after an eviction, by shift tertile} (\%), MEMENTO vs.\ SnapKV with reselection every turn as in Table~\ref{tab:ev-holes}, over the boundaries with at least 8 turns left (60 / 57 / 52 sessions per column).}
  \label{tab:ev-shift-kept}
  \begin{tabular}{@{}cccc@{}}
    \toprule
    $k$ & Low shift                      & Mid shift                      & High shift                     \\
    \midrule
    1   & 93.3 vs.\ 93.5 ($-0.2$)        & 88.6 vs.\ 89.0 ($-0.4$)        & 84.1 vs.\ 83.4 (+0.7)          \\
    2   & 91.1 vs.\ 91.9 ($-0.8$)        & 86.1 vs.\ 85.4 (+0.7)          & 83.0 vs.\ 81.7 (+1.3)          \\
    4   & 87.7 vs.\ 88.0 ($-0.3$)        & 83.1 vs.\ 80.8 (+2.3)          & 80.7 vs.\ 78.2 (+2.5)          \\
    8   & \textbf{82.2 vs.\ 76.5 (+5.7)} & \textbf{78.6 vs.\ 70.5 (+8.1)} & \textbf{75.8 vs.\ 66.3 (+9.5)} \\
    \bottomrule
  \end{tabular}
\end{table}

\subsection{Additional Ablations}
\label{app:ablations}

This subsection adds two ablations to Section~\ref{sec:exp-ablation}, on Muse-Glimmer-30B at the default setting unless stated otherwise.

\begin{table}[t]
  \centering
  \footnotesize
  \setlength{\tabcolsep}{4pt}
  \renewcommand{\arraystretch}{0.87}
  \caption{\textbf{Prefill reread.} Solved $\tau^2$-bench tasks (of 114 / 97), accuracy in parentheses, with the reread copy of the first prompt placed after each $B_0$-token chunk (Algorithm~\ref{alg:memento-prefill}) or after the whole prompt; mean rule, except Qwen3.8-27B (no-refresh). Bold: the better variant where the two differ by more than a few tasks.}
  \label{tab:ablation-prefill}
  \begin{tabular}{ll cc}
    \toprule
    Model                    & Copy placed after & telecom            & banking   \\
    \midrule
    Muse-Glimmer-30B         & each chunk        & \textbf{86} (75.4) & 18 (18.6) \\
                             & whole prompt      & 70 (61.4)          & 18 (18.6) \\
    \midrule
    Qwen3.8-27B (no-refresh) & each chunk        & 95 (83.3)          & 21 (21.6) \\
                             & whole prompt      & 94 (82.5)          & 19 (19.6) \\
    \bottomrule
  \end{tabular}
\end{table}

\noindent\textbf{Rereading the first prompt.}
Table~\ref{tab:ablation-prefill} replaces the copy after each $B_0$-token chunk of Algorithm~\ref{alg:memento-prefill} with one copy of the whole prompt after the prompt, as KVzip does \citep{kim2025kvzip}. The two placements coincide when the prompt fits one prefill chunk, as on BrowseComp-Plus, so the comparison runs on $\tau^2$-bench. \textbf{A copy after each chunk is never worse}, lifts Muse-Glimmer-30B on telecom from 61.4\% to 75.4\%, and lets one rule score both the prompt and the stream.

\begin{table}[t]
  \centering
  \footnotesize
  \setlength{\tabcolsep}{5pt}
  \renewcommand{\arraystretch}{0.95}
  \caption{\textbf{Reader versus writer attention.} BrowseComp-Plus accuracy (\%) at $M=4096$, by what measures an entry and how its successive measurements are merged. Every method scores an entry at each instant as it always does; only the merge changes. \emph{Sum} adds the measurements, \emph{Latest} keeps only the newest one, and \emph{Mean} averages them, as \textsc{CommitRecall} merges credits. $^\dagger$: the method's own rule; MEMENTO's Sum row is the Sum rule of Table~\ref{tab:score-rule}. Bold: best per column.}
  \label{tab:reread-mean}
  \begin{tabular}{@{}llcc@{}}
    \toprule
    Method, measured by                             & Merge            & Muse-Glimmer-30B & Qwen3.8-27B   \\
    \midrule
    H2O                                             & Sum$^\dagger$    & 32.5             & 38.5          \\
    \quad\textit{every later token}                 & Mean             & 39.0             & 46.0          \\
    \midrule
    SnapKV                                          & Latest$^\dagger$ & 32.0             & 36.5          \\
    \quad\textit{newest 32 tokens at each eviction} & Mean             & 37.5             & 45.5          \\
    \midrule
    MEMENTO                                         & Sum              & 43.5             & 44.0          \\
    \quad\textit{rereads}                           & Mean$^\dagger$   & \textbf{51.0}    & \textbf{48.5} \\
    \bottomrule
  \end{tabular}
\end{table}

\noindent\textbf{Reader versus writer attention.}
Table~\ref{tab:reread-mean} gives H2O and SnapKV MEMENTO's mean merge, and gives MEMENTO H2O's sum, so that each comparison differs only in which attention measures an entry; RocketKV uses SnapKV's vote with a longer window and is left out. MEMENTO is ahead under either merge: under the mean it reaches 51.0\% and 48.5\%, against at most 39.0\% and 46.0\% for H2O and SnapKV, and under the sum 43.5\% and 44.0\%, against 32.5\% and 38.5\% for H2O. What separates MEMENTO from the baselines is the attention of the rereads, not the merge.

\FloatBarrier
\section{Detailed Related Work}
\label{app:related-work}

\noindent\textbf{Query-dependent KV cache eviction.}
Besides the methods of Section~\ref{sec:related_work}, Scissorhands exploits
the persistence of importance across steps \citep{liu2023scissorhands},
Keyformer accumulates a Gumbel-softmax score over the prompt and the generated
tokens and keeps key tokens next to a recent window \citep{adnan2024keyformer},
and FastGen adapts the retention policy to per-head attention profiles
\citep{ge2024model}. Like PyramidKV and Ada-KV, CAKE and HeadKV reallocate the
budget: CAKE sizes each layer's cache from the spatial and temporal dynamics of
its attention \citep{qin2025cake}, and HeadKV gives heads that retrieve and
reason a larger share \citep{fu2025heads}. Because long generations come to
dominate the cache, a recent line also compresses during decoding: SCOPE keeps
the prefill cache and selects heavy hitters of the decoding phase in a sliding
window \citep{wu2025scope}, R-KV removes redundant tokens from reasoning traces
by combining attention with key similarity \citep{cai2025rkv}, and TriAttention
scores keys in the pre-RoPE space with a trigonometric model of the query--key
distance \citep{mao2026triattention}. Benchmarks show that such methods fail
easily on long-context tasks \citep{yuan2024kv}, and SCBench evaluates them when one
cache serves several follow-up queries and finds that every method with
sub-linear memory degrades in that regime \citep{li2025scbench}.

\noindent\textbf{Query-agnostic and attention-free retention scores.}
RazorAttention \citep{tang2025razorattention} and DuoAttention
\citep{xiao2025duoattention} assign budgets by head role instead of scoring
entries, preserving the full cache only for retrieval heads. KVzip's
reconstruction pass issues a repeat instruction and teacher-forces the context,
which makes a single compressed cache reusable across many later queries
\citep{kim2025kvzip}; MEMENTO's reread re-feeds the chunk's own content without
such an instruction, so each entry is scored by the cue it would itself supply.
Where FastKVzip removes the cost of the reconstruction pass by learning a gate,
MEMENTO keeps the training-free reread and removes its serial cost by
scheduling, which leaves the score interpretable as attention from a witness
query (Section~\ref{sec:theory}). Our rereading should not be confused with RE2
\citep{xu2023reread}, which has the model read the input question twice to
improve its answer; MEMENTO rereads its own context to decide what to keep, and
adds nothing to the prompt.

\noindent\textbf{Learned eviction policies.}
A separate line trains the retention decision instead of reading it off a
statistic. Dynamic Memory Compression retrofits a pretrained model, on a small
fraction of its pretraining data, to decide online whether each new key--value
pair is appended to the cache or merged into the previous one, with a
compression ratio learned per head and layer \citep{nawrot2024dmc}. Locret adds
a small retaining head to every layer that scores the causal importance of each
cache unit, trained on a frozen backbone, and is compatible with chunked
prefill \citep{huang2025locret}. TRIM-KV trains per-head retention gates that
give every token a score at creation time, decaying with its age, by
distillation from the frozen model under a capacity loss; eviction drops the
lowest-scoring entries \citep{bui2026trimkv}. Appendix~\ref{app:fastkvzip}
describes DBTrimKV \citep{bui2026dbtrimkv}, runs it and FastKVzip against
MEMENTO, varies DBTrimKV's training data, and sets out the trade-off between
learned and training-free eviction.

\noindent\textbf{Cache reuse across turns and serving systems.}
Systems work treats the cache as a reusable object: PagedAttention manages
it in non-contiguous blocks \citep{kwon2023efficient}, SGLang reuses shared
prefixes through a radix-structured cache \citep{zheng2024sglang}, Prompt
Cache reuses attention states of modular prompt segments
\citep{gim2024prompt}, and CacheBlend fuses precomputed caches of retrieved
chunks \citep{yao2025cacheblend}. These systems decide what to keep or reuse
at the level of text segments and do not score individual entries for future
accessibility. A second line retains all entries but retrieves a subset per
step, including Quest \citep{tang2024quest}, MInference
\citep{jiang2024minference}, SOCKET, which scores tokens with soft
locality-sensitive hashing collisions \citep{joshi2026socket}, landmark tokens \citep{mohtashami2023landmark}
and block-level context memory \citep{xiao2024infllm}; it avoids irreversible
loss at the cost of retaining the memory. Orthogonally, prompt or context
compression shortens the input itself
\citep{jiang2023llmlingua,mu2023learning,ge2024incontext}, which discards
surface form rather than deciding which cached entries survive. Agentic
frameworks interleave reasoning, tool calls, and observations
\citep{yao2023react,shinn2023reflexion} and manage context by paging text
between tiers \citep{packer2023memgpt}.

\noindent\textbf{Geometry and mechanism of attention retrieval.}
The dual of the retrieval cells, the weighted Delaunay graph of
Appendix~\ref{app:theory-cells}, is also the structure on which
approximate-nearest-neighbor search builds its proximity graphs
\citep{malkov2020efficient}. On the mechanism side, induction heads show that
a repeated prefix can retrieve its earlier continuation
\citep{olsson2022induction}, retrieval heads localize long-context factual
recall to a small set of heads \citep{wu2025retrieval}, and position effects
in long contexts show that availability alone does not imply use
\citep{liu2024lost}. These results motivate rereading as a test of
accessibility, and we treat the question of which heads produce our scores
as empirical.

\end{document}